\documentclass{article} 
\usepackage{iclr2027_conference,times}
\usepackage{algorithm}
\usepackage{algpseudocode}
\usepackage{makecell}

\usepackage{amsmath,amsfonts,bm}

\def\eqref#1{equation~\ref{#1}}

\def\1{\bm{1}}

\DeclareMathAlphabet{\mathsfit}{\encodingdefault}{\sfdefault}{m}{sl}
\SetMathAlphabet{\mathsfit}{bold}{\encodingdefault}{\sfdefault}{bx}{n}

\definecolor{nicepurple}{RGB}{148,0,211}

\usepackage{url}
\usepackage{graphicx}

\usepackage[colorlinks = true,
            linkcolor = black,
            urlcolor  = blue,
            citecolor = teal,
            anchorcolor = blue]{hyperref}

\usepackage{enumitem}

\usepackage{wrapfig,bm,amsmath}  

\title{Analytic Policy Gradients for Contact-Rich Loco-Manipulation in Soft Robots}

\author{%
Luke Strgar and Sam Kriegman
\\Northwestern University
}

\usepackage{xcolor}
\definecolor{editcolor}{RGB}{205, 85, 0}
\newcommand{\edit}[1]{\textcolor{black}{#1}}

\usepackage{float}

\iclrfinalcopy 
\begin{document}

\maketitle

\begin{abstract}

Analytic policy gradients are widely considered impractical for contact-rich manipulation, where contact discontinuities induce bias and stiff or chaotic dynamics can produce high-variance estimates and exploding gradients over long horizons. Contrary to this view, we demonstrate contact-rich, soccer-inspired loco-manipulation in soft robots with up to 2,420 actuated springs, trained end-to-end with first-order gradients through simulation and control. On one commodity GPU, a single agent learned to locate, pursue, dribble, and kick the ball through the goal in 100 gradient steps---less than a minute of wall-clock time. In multi-agent settings, cooperative ``passing'' emerged strictly from task loss without explicit behavioral shaping, and in a competitive setting a defender---tasked with preventing goals---reduced its opponents' scoring rate by up to $60\%$. Gradient analysis reveals that sustained contact events inflate gradient energy by up to two orders of magnitude and leave \edit{per-}window gradients largely misaligned, yet \edit{sufficient gradient aggregation} yields a reliable signal. We also find that gradient energy is skewed away from the wide output layer that drives spring actuation, starving it of the sparse contact-mediated learning signal under plain stochastic gradient descent (SGD). With per-layer rescaling, SGD nearly matches Adam without per-coordinate adaptation. We release our simulator and task environment as a scalable, fully differentiable foundation for contact-rich, multi-agent learning. 

\end{abstract}

\vspace{-2pt}

\begin{figure*}[h!]
    \centering
\includegraphics[width=\textwidth]{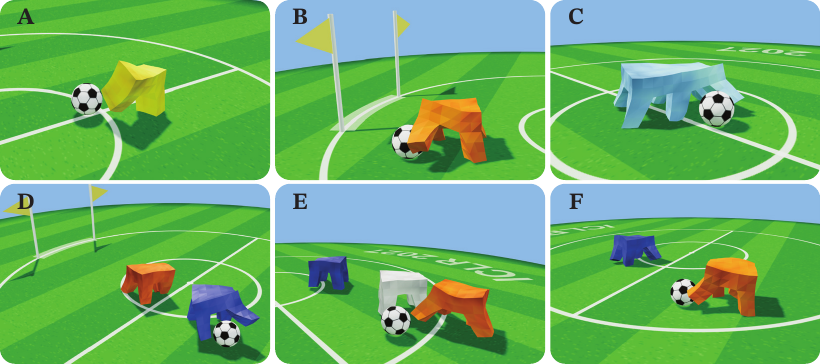}
    \caption{\textbf{Soft robot soccer.} A biped (\textbf{A}), quadruped (\textbf{B}), and hexapod (\textbf{C}) learned to approach, dribble, kick, and score in 100 analytic policy gradient updates. A cooperative pair (\textbf{D}, \textbf{F}) trained with a shared policy and objective demonstrated emergent ``passing'' to transport the ball to the goal. A defender (white body, \textbf{E}) learned to guard the ball near the boundary to obstruct transport.}
    \label{fig:intro:teaser}
    \vspace{-5pt}
\end{figure*}

\section{Introduction}
\label{sec:intro}


Soft robots replace rigid links and joints with compliant bodies, so that behavior arises from continuum deformation rather than from rotation about a fixed set of axes \citep{kim2013soft}. That such compliant structures can do useful work has ample precedent in the natural world: elephant trunks, octopus arms, and caterpillar bodies exhibit dexterous manipulation and adaptive locomotion through actuation of soft tissue alone \citep{kier1985tongues}. The promise of realizing these capabilities in machines is of interest practically---compliance yields safe human–robot interaction, robustness to impact, and conformal grasping \citep{cianchetti2018biomedical}---and scientifically, because soft bodies pose a distinct control problem \citep{rus2015design}. With many degrees of freedom (DoFs) and low mechanical impedance, a continuum body admits no general-purpose low-dimensional action space that preserves its compliant repertoire \citep{pfeifer2012challenges}.

Optimizing policies with large action spaces is difficult for model-free reinforcement learning. Yet reinforcement learning is the dominant paradigm for controlling rigid-body robots, where, by contrast to soft robots, joints form a native low-dimensional action space. Because the variance of trial-and-error (zeroth-order) gradient estimation scales with the action dimension \citep{suh2022differentiable, mohamed2020montecarlo}, these methods are tractable at tens of DoFs but demonstrably strained beyond that \citep[\edit{see also Appx.~\ref{reinforce-baseline}}]{xu2021accelerated, schumacher2023deprl}. As a result, prior work in large action spaces has engineered the problem back down to size by, for example, performing unsupervised learning of coherence across actuators to guide exploration \citep{schumacher2023deprl} or inserting a low-dimensional interface between policy and actuators \citep{lee2019scalable}. Soft-robot control has done the same by reducing behavior to low-dimensional, open-loop policies \citep{cheney2013unshackling} and confining bodies to simple, small, often 2D morphologies \citep{bhatia2021evolution}.

Rather than engineering the morphology or action space to accommodate the sample complexity of reinforcement learning, an alternative approach to policy optimization is via the first-order gradients---often referred to as analytic policy gradients---exposed by a differentiable simulator \citep{hu2019taichi,hu2019chainqueen,freeman2021brax}. These are exact gradients of the objective, as in supervised learning, and their variance does not scale with the action dimension \citep{suh2022differentiable, mohamed2020montecarlo}. 
Analytic policy gradients have been used to train closed-loop locomotion policies for rigid 
\citep{xu2021accelerated,georgiev2024adaptive,xing2024stabilizing}
and soft
\citep{ma2021diffaqua,strgar2024evolution,sato2025computational} bodies,
and manipulation
policies for rigid \citep{Xu-RSS-21,huang2021plasticinelab,xing2024stabilizing}
and
soft \citep{wang2023diffusebot,qiao2021differentiable}
bodied effectors.
%
Multi-agent systems have been optimized through differentiable simulators, but agents were either modeled as contact-free point masses \citep{zhang2025learning} or devoid of dynamics altogether \citep{kuroki2023collective}.

Here we demonstrate for the first time contact-rich loco-manipulation in soft robots trained with analytic policy gradients. In a soccer-inspired task, legged robots---a biped, quadruped, and hexapod---learned to locate, pursue, dribble, and kick the ball through the goal
in 100 gradient steps---less than a minute of wall-clock time on a commodity GPU. In multi-agent settings, cooperating agents learned ``passing'' from the task objective alone, without behavioral shaping, and in a competitive setting a defender trained to prevent goals reduced its opponents' scoring rate by 60\%.
To the best of our knowledge, this represents the first instance of multi-agent learning in a differentiable, contact-rich environment. 

Our method is deliberately minimal: egocentric observations are mapped to actions by a deterministic policy (Sect.~\ref{sec:methods:neural-controller}), which is optimized by backpropagating the task loss through 500-step windows of differentiable physics (Sect.~\ref{sec:methods:differentiable-simulator}) over long-horizon episode rollouts (Fig.~\ref{fig:methods:episode-rollout}). The closest prior work, SHAC \citep{xu2021accelerated}, trained rigid-body locomotion with analytic policy gradients truncated at 32-step window boundaries and depended on a learned critic---without it, no task was solved. Despite the added complexity of our setting---soft bodies in place of rigid, an order of magnitude larger action space, and an extension to contact-rich loco-manipulation---we found the critic unnecessary. 


That bare analytic policy gradients suffice for closed-loop, contact-rich loco-manipulation over long-horizon episodes is surprising---they are widely considered impractical in this setting. \citet{suh2022differentiable} catalogue several reasons including estimator bias induced by contact discontinuities and variance from stiff or chaotic dynamics that can compound into exploding gradients over long horizons \citep{metz2021gradients}. \citet{antonova2023rethinking} found, in a setting similar to ours---a mass-spring deformable body in dynamic contact with a rigid object---that gradients were frequently incorrect, despite forward simulation appearing realistic. \citet{newburry2024reviewdiffsim} summarizes the resulting practice: successful uses of analytic policy gradients have typically been confined to fixed initial states, open-loop control, short horizons, or simplified contact models. In more complex settings they often require augmentation: a learned critic \citep{xu2021accelerated}, noise injected to smooth the objective or a blend of first- and zeroth-order estimates \citep{suh2022differentiable}, global search in lieu of descent \citep{antonova2023rethinking}, or gradients used only to generate trajectories that a policy later imitates \citep{mora2021pods}.

We characterized the gradients underlying our results and found certain predicted pathologies present but tractable. Under sustained robot--ball contact, gradient energy rose by up to two orders of magnitude, and contact gradients exhibited near-zero pairwise alignment; nonetheless, \edit{adequate aggregation of per-window gradients---via a large batch size or many small batch updates}---yielded a reliable training signal. We also observed an imbalanced gradient allocation, concentrated away from the wide output layer driving robot actuation. Stochastic gradient descent, with a single learning rate, followed this allocation and performed poorly, while Adam and SGD with per-layer rescaling redistributed update energy across layers and achieved similar, superior results. 

\edit{To summarize, the contributions of this work are as follows. First, we provide the first demonstration that bare analytic policy gradients---without a learned critic, stochastic smoothing, or zeroth-order estimates---are practical for closed-loop, contact-rich loco-manipulation in soft robots. Second, we characterize the gradients underlying this result, showing, most importantly, that per-window contact gradients are large and mutually misaligned, yet aggregate into a usable signal with a sufficient number of windows. In addition, the failure of SGD can be attributed to a layer-wise skew in gradient energy and thus largely corrected through per-layer rescaling. Finally, we demonstrate cooperative and competitive multi-agent play in the same environment, which represents---to the best of our knowledge---the first instance of multi-agent learning in a differentiable, contact-rich setting.} We release our simulator and task environment as a platform for future work.


\begin{wrapfigure}{r}{2.1in}
  \vspace{-50pt}
  \centering
\includegraphics[width=2.1in]{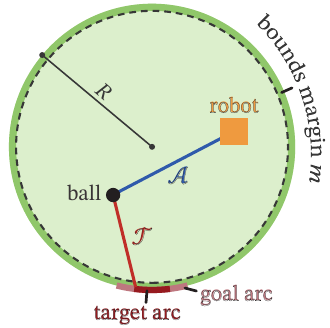}
\vspace{-14pt}
\caption{\textbf{Task geometry.}
Robots played a soccer-inspired loco-manipulation game on a circular field ($R = 3.5$~m), scoring by transporting the ball through a 1.75~m ``goal'' arc. Task objectives (Sect.~\ref{sec:methods:objective}) included minimizing the robot--ball distance $\mathcal{A}$ and the ball's distance $\mathcal{T}$ to the ``target'' arc, the goal's inner 50\%. A boundary penalty applied when the ball was within margin $m$ of the field's edge, or beyond it. Drawn to scale.}
  \label{fig:methods:task-geometry}
  \vspace{-30pt}
\end{wrapfigure}

\section{Methods}
We trained neural control for soft robot loco-manipulation with analytic gradients through a differentiable simulator. Section~\ref{sec:methods:task} defines the task, Sect.~\ref{sec:methods:soft-robots} the soft robots, and Sect.~\ref{sec:methods:neural-controller} the neural controllers that drove them. Section~\ref{sec:methods:differentiable-simulator} presents the differentiable simulator that computed the environment's dynamics. Sections~\ref{sec:methods:episode-distribution}--\ref{sec:methods:optimization} describe training: the episode distribution, the objective, gradient computation through simulation rollouts, and optimization.

\subsection{Task}
\label{sec:methods:task}

Robots were tasked with transporting---kicking, dribbling, passing---a ball toward and through a goal, a soccer-inspired formulation of loco-manipulation. We investigated this task in three settings: (1) a \textbf{single agent}; (2) a \textbf{cooperative} pair; and (3) a \textbf{competitive} setting in which the pair faced an opposing defender, charged with preventing goals. All three were instances of one environment with the field, ball, physics, and rules held constant. The field was an origin-centered circle of radius $R = 3.5$~m (Fig.~\ref{fig:methods:task-geometry}) marked on flat ground. The goal was a 1.75~m arc on the boundary line ($\approx 8\%$ of the field's circumference). A goal was scored when the ball's center of mass crossed the boundary within the goal arc. Other ball--boundary crossings incurred a penalty, but the ball remained in play. Robots could cross the boundary freely. \edit{The field was not a simulated object: robots and the ball moved on an unbounded plane (Sect.~\ref{sec:methods:differentiable-simulator}), and the field entered only through the objective (Sect.~\ref{sec:methods:objective}), observations (Sect.~\ref{sec:methods:neural-controller}), and the episode distribution (Sect.~\ref{sec:methods:episode-distribution}). A circle was chosen so that the boundary reduced to a single radial distance; alternative field geometries may be realized through corresponding changes to those components.}


\subsection{Soft robots}
\label{sec:methods:soft-robots}

Robots were built from soft, actuated voxels modeled as mass-spring networks (Fig.~\ref{fig:methods:soft-robot}) \citep{hiller2012automatic,cheney2018scalable,kriegman2020xenobots,strgar2026accelerated}. Each voxel was a 0.1~m cube: point masses were positioned at the eight corners and springs connected masses along cube edges and face diagonals. Voxels were arranged contiguously to form legged robot morphologies, namely a biped, quadruped, and hexapod, with adjacent voxels sharing incident masses and springs. In multi-agent settings, all robots shared the quadruped morphology. Legs were sheared outward and tapered to avoid self-collision during locomotion. We refer to the resulting configuration as the robot's \emph{rest pose}---each spring's free length was initialized to the distance $\bar{\ell}_0$ between its endpoint masses so the mass-spring network was stress-free by construction. \edit{The simulator (Sect.~\ref{sec:methods:differentiable-simulator}) accepts any numerically stable mass–spring configuration; cubic voxels served only as a convenience in constructing the bodies studied here.}


\subsection{Neural control}
\label{sec:methods:neural-controller}
Observations were egocentric: the robot perceived only relations among itself and the task objects---ball, goal, field center, and, when present, other robots. Thirty-two sensors were positioned by farthest point sampling \citep{eldarfps} at masses across a robot's body (Fig.~\ref{fig:methods:soft-robot}), and each measured its distance to task objects. Readings were grouped by object and mean-centered within each group, discarding range and yielding a body-frame directional layout of the scene. Ranges entered separately as center-of-mass distances among task objects and the robot itself, together with scalar rates such as the robot's closing rate toward the ball and the ball's toward the goal. Finally, 10 sinusoidal clock signals ($\approx 2.4$~Hz; equally spaced phases) provided a gait-timing reference \citep{ijspeert2008central}. Every input was invariant to rotations and translations of the world frame.


Observations were mapped to actions by a multi-layer perceptron with two hidden layers of width 128, each followed by ReLU activation and layer normalization. A $\tanh$ output layer produced one action, \mbox{$a \in [-1, 1]$}, per spring (Sect.~\ref{sec:methods:soft-robots}), modulating its free length in the simulator (Sect.~\ref{sec:methods:differentiable-simulator}). Cooperating robots shared a single network, \edit{which was evaluated once per robot on its own observations to produce that robot’s actions. Gradients from both robots accumulated into the shared parameters, and} each robot's clock phases were shifted to break symmetry. Across morphologies and task settings, networks comprised up to 343,796 parameters, hereafter denoted $\theta$. See Appendix~\ref{sec:appendix:controller-details} for additional detail.

\begin{figure}[t!]
    \centering
    \includegraphics[width=0.95\textwidth]{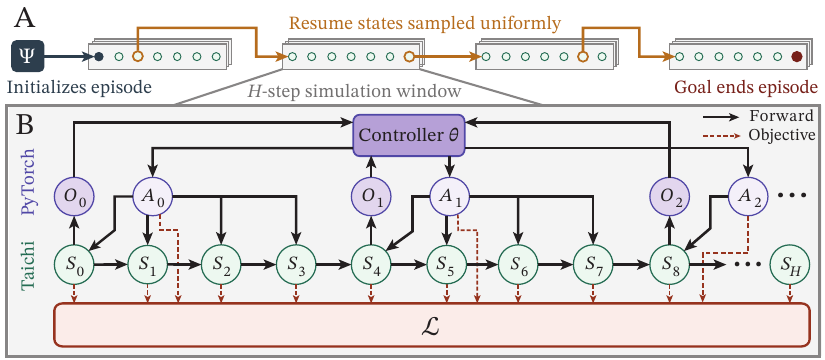}
    \caption{\textbf{Training episode rollout.} (\textbf{A}) A batch of $B$ episodes was initialized from prior distribution $\Psi$ and unrolled across overlapping $H$-step simulation windows. Noninitial windows began from simulation states sampled uniformly from predecessor windows, and episodes terminated when a goal was scored. (\textbf{B}) Each window advanced from its initial state $S_0$ by interleaving forward simulation with calls to the PyTorch-based controller. Every $n=4$ steps, the controller, with parameters $\theta$, mapped observation $O_i$ from the Taichi-based simulator's state to action $A_i$, held constant for the next $n$ simulation steps. The complete forward rollout---spanning states, observations, actions, and parameters---was end-to-end differentiable. State and action terms accumulated into the window objective $\mathcal{L}$, and analytic gradients $\partial \mathcal{L} / \partial \theta$ were computed by reverse-mode automatic differentiation.}
    \label{fig:methods:episode-rollout}
    \vspace{-8pt}
\end{figure}

\subsection{Differentiable simulator}
\label{sec:methods:differentiable-simulator}
The differentiable simulator was adapted from \citet{strgar2026accelerated} to add the dynamics of a rigid spherical body (the manipulated ball), frictional contact between robots and the ball, and robot--robot collisions.

Robots were simulated as point masses connected by springs (Sect.~\ref{sec:methods:soft-robots}), and the ball as a rigid, solid sphere with a radius of 17.5~cm. Each spring exerted a Hookean restoring force of magnitude $f = k_s (\ell - \ell_0(a))$ on its endpoint masses, along the spring axis. Here, $k_s$ is the spring constant, $\ell$ is the spring's actual length, and $\ell_0(a) = \bar{\ell}_0 (1 + 0.065 a)$ its free length, modulated about the initial rest-pose length $\bar{\ell}_0$ by the controller's action $a \in [-1, 1]$ (Sect.~\ref{sec:methods:neural-controller}). The controller was invoked once every $n=4$ simulation steps ($\approx 83$~Hz), and actions were held constant between calls.
Simulation states were advanced by semi-implicit Euler integration with $\Delta t = 3$~ms under gravity with viscous damping of all velocities. 

Robot and ball collisions with the flat ground plane were resolved with continuous time-of-impact handling, with restitution and Coulomb friction. Robot--ball contact was penalty-based: interpenetration produced a normal spring--damper force and a Coulomb friction force opposing relative tangential motion. 
Collisions produced torque on the ball and friction at the contact point, so the ball could roll, spin, and be kicked and dribbled. In multi-agent settings, robot--robot contact was modeled as a frictionless spring--damper acting between cross-robot mass pairs. Self-collision within a robot's body was not modeled.

The simulator was written in the Taichi programming language \citep{hu2019taichi}, providing GPU acceleration and analytic simulation gradients via reverse-mode automatic differentiation \citep{hu2019difftaichi}. 
Because observations and actions passed directly between simulation state and our PyTorch-based controller (Sect.~\ref{sec:methods:neural-controller}), gradients flowed end-to-end through physics and control (Sect.~\ref{sec:methods:gradient-computation}). Our complete simulator, including parameter configurations, will be provided with the released code. Parameters were not calibrated to a physical system; reported units are nominal.

\subsection{Episode distribution}
\label{sec:methods:episode-distribution}
Training episodes were sampled from a prior distribution, $\Psi$, over initial robot, ball, and goal positions. Robot positions were area-uniform within the field (Sect.~\ref{sec:methods:task}). The ball, which always spawned at rest, was placed uniformly in angle and radial distance from the field center, biasing it away from the boundary. Finally, the goal arc position was uniform on the boundary. Samples were rejected and redrawn if any two robots, the ball and any robot, or the ball and goal fell within a minimum separation, chosen so that no robot spawned overlapping another and no episode began nearly solved. 

Rollouts ran in a fixed batch of $B$ parallel environments, or \emph{slots}. Each slot was simulated in successive windows of $H=500$ steps ($1.5$~s of simulation time; Sect.~\ref{sec:methods:differentiable-simulator}; Fig.~\ref{fig:methods:episode-rollout}A), with gradients truncated at window boundaries (Sect.~\ref{sec:methods:gradient-computation}). At the controller's clock frequency (Sect.~\ref{sec:methods:neural-controller}), each window spanned $\approx 3.6$ gait cycles. In the first training step, windows began with episodes drawn from $\Psi$, with robots placed in their rest pose (Sect.~\ref{sec:methods:soft-robots}). In subsequent steps, each window began from a state sampled uniformly at random from its predecessor within the same slot. A slot thus advanced through a lineage of windows within a single episode. \edit{Because resume states were sampled uniformly, an episode advanced an expected $H/2$ steps per update, so window length determined how quickly---in training steps---episode states advanced.} \edit{Sensitivity to window length is examined in Appendix~\ref{window-length-sweep}.}

A scored goal (Sect.~\ref{sec:methods:task}) truncated the window, ending the episode and its lineage. Window lineages also terminated once reaching a depth of 27 windows (20~s of expected simulation time). This cap guaranteed a reliable inflow of fresh episodes and bounded the age of resumed states independent of policy performance. Terminated slots were refilled from $\Psi$, but in the single-agent setting, robots were not placed at rest. Instead, the initial pose and velocity were sampled from mid-gait states harvested from the preceding step's rollouts and translated to the new episode's spawn positions. Multi-agent settings always initialized from rest pose.

\subsection{Objective}
\label{sec:methods:objective}
Consider a window of $H$ simulation steps (Sect.~\ref{sec:methods:episode-distribution}). At step $t$, let $b_t \in \mathbb{R}^2$ denote the ball's planar position and $c^{(r)}_t \in \mathbb{R}^2$ the planar center of mass of robot $r$. Let $t_G$ equal the first step at which the ball crossed the goal arc (Sect.~\ref{sec:methods:task}) or $H$ if no goal occurred. Because a goal truncated the window, no loss term accrued past $t_G$.

Let $a_t \in [-1,1]^S$ denote the actions (Sect.~\ref{sec:methods:neural-controller}) applied at window step $t$ to the $S$ springs across all goal-scoring robots (either a single agent or a cooperating pair). Define $t_A$ as the step at which any goal-scoring robot first contacted the ball (Sect.~\ref{sec:methods:differentiable-simulator}) or $H$ if no contact occurred.

The per-window goal-scoring loss was a sum of four terms, $\mathcal{L}_G = \mathcal{A} + \mathcal{T} + \mathcal{B} + \mathcal{E}$, and the optimized objective (Sect.~\ref{sec:methods:optimization}) was the summed window loss over a batch of $B$ rollouts.

\textbf{Approach}, $\mathcal{A} = 1/ (H \bar{d}_\mathcal{A}) \sum_{t<t_A} \; \min_r \bigl\lVert c^{(r)}_t - b_t \bigr\rVert$, charged the nearest goal-scoring robot's \\ distance to the ball at every step before first contact.
The normalizing constant, $\bar{d}_\mathcal{A}$, is a Monte-Carlo estimate of the expected initial minimum robot--ball distance under $\Psi$ (Sect.~\ref{sec:methods:episode-distribution}).

\textbf{Transport}, $\mathcal{T} = 1/(H \bar{d}_\mathcal{T}) \sum_{t \,:\, \lVert b_t \rVert \, <  \, R} D_G(b_t)$, charged the ball's distance to the goal, summed over steps at which the ball was in play (inside the field radius $R$; Sect.~\ref{sec:methods:task}).
$D_G$ is the distance to the inner 50\% of the goal arc (hereafter the target arc; Fig.~\ref{fig:methods:task-geometry}). When the ball's bearing lies within the target arc, $D_G$ is purely radial; otherwise, it is the distance to the nearest endpoint of the target. Analogous to $\bar{d}_\mathcal{A}$, $\bar{d}_\mathcal{T}$ is the expected initial $D_G$ under $\Psi$.


In the single-agent setting the sum was replaced by the window's terminal value, $\mathcal{T} = D_G(b_{t_G}) / \bar{d}_\mathcal{T}$. There, we found the summed form produced conservative dribbling or poorly aimed kicks, whereas charging only the terminal position left the trajectory unconstrained while still demanding accurate shots.

\textbf{Bounds}, $\mathcal{B} = 1/H\sum_t \rho(b_t)$ with $\rho(b) = \gamma \max\!\big(0,\, \|b\| - (R - m)\big)$, charged when the ball was near or beyond the field boundary (Sect.~\ref{sec:methods:task}).
The margin, $m$, is equal to the ball's radius, so the penalty was incurred when the ball's edge reached the boundary (excluding the goal's angular sector \edit{within the field}). The penalty slope was $\gamma = 0.4~\text{m}^{-1}$.

\textbf{Effort}, $\mathcal{E} = \lambda/(HS)\sum_t \|a_t\|^2$ with $\lambda = 0.05$, penalized actuation energy to encourage efficient loco-manipulation.


In the competitive setting, the defender network was trained with the per-window loss $\mathcal{L}_D = \mathcal{A}_D - \mathcal{T} + \mathcal{B} + \mathcal{E}_D$, where $\mathcal{A}_D$ and $\mathcal{E}_D$ are the approach and effort terms applied to the defender, and $\mathcal{T}$ takes the summed form.


\subsection{Gradient computation}
\label{sec:methods:gradient-computation}
Let $\mathcal{L} \in \{\mathcal{L}_G, \mathcal{L}_D\}$ denote the objective (Sect.~\ref{sec:methods:objective}) and $\theta$ the corresponding controller parameters (Sect.~\ref{sec:methods:neural-controller}). In each training window (Sect.~\ref{sec:methods:episode-distribution}), analytic gradients $\partial \mathcal{L} / \partial \theta$ were computed by backpropagation through the full $H$-step window. Gradients did not cross window boundaries, and no alternative mechanism---e.g., a terminal value function \citep{xu2021accelerated}---was used to approximate gradients or assign credit beyond the window.

The PyTorch controller and Taichi simulator produced two separate computational graphs, each differentiated natively, with values and gradients exchanged on-GPU via Taichi kernels that read and wrote PyTorch tensors. During the forward pass, observations were passed from simulation state to the controller, which was evaluated, and its action written back into simulation state. The backward pass unwound both graphs in reverse, exchanging gradients at the same boundaries: each action received the sum of its gradients over the $n$ simulation steps it governed (Sect.~\ref{sec:methods:differentiable-simulator}), and each observation accumulated its gradient back into the simulator state it was read from. Observations were therefore differentiable inputs, not detached sensor readings.

No stop-gradient operations were applied to simulator or controller states, and all classes of contact---robot--ball, robot--robot, robot--ground, and ball--ground---were included in the backward computation. Contact events were treated piecewise, with gradients computed in the locally active branch. The discrete branch-switching decision itself was not differentiated, and event times $t_A$ and $t_G$, which masked the objective's accumulators (Sect.~\ref{sec:methods:objective}), were treated as constants during the backward pass.

\subsection{Optimization}
\label{sec:methods:optimization}
\begin{figure}[t!]
    \centering
    \includegraphics[width=\textwidth]{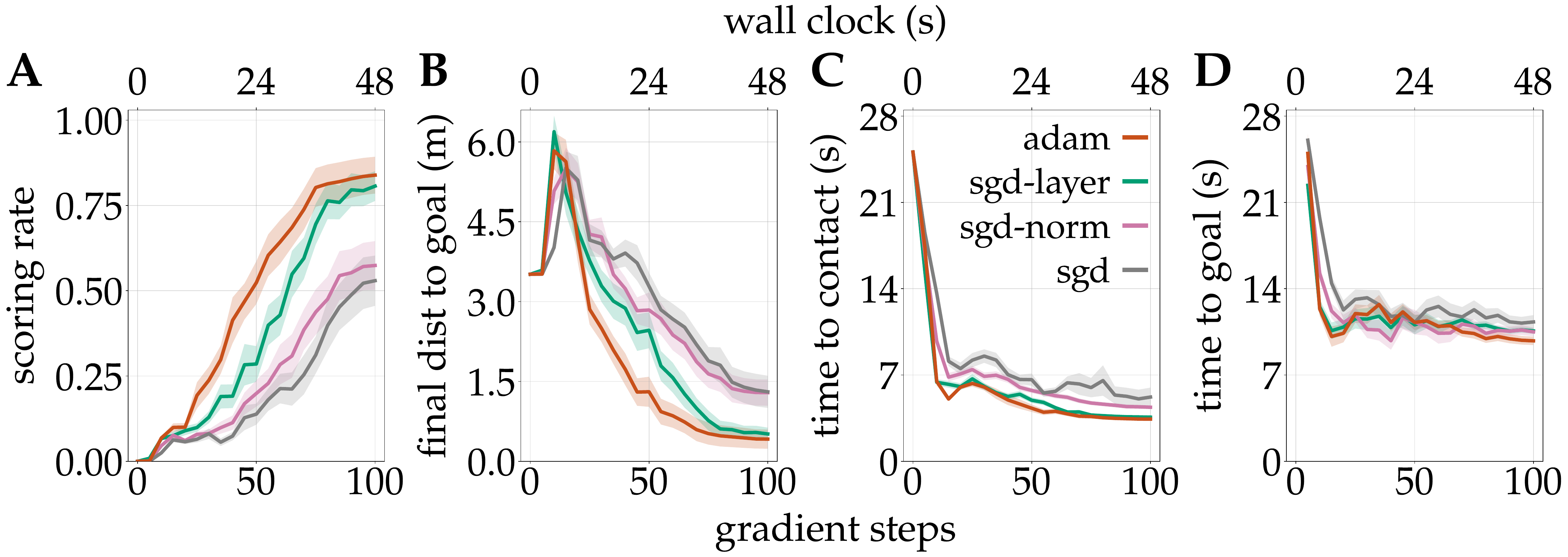}
    \vspace{-20pt}
    \caption{\textbf{Single-agent performance.} A quadruped was trained for 100 gradient steps with four optimizers and evaluated every fifth step on a fixed set of 500 episodes drawn from $\Psi$. Performance was measured as scoring rate (\textbf{A}), the ball's final distance to goal (\textbf{B}), time to first robot--ball contact over episodes with contact (\textbf{C}), and time to goal over scoring episodes (\textbf{D}) (mean $\pm$ standard error over 20 seeds). All optimizers learned locomotion nearly identically (C), but varied widely in scoring and manipulation (A, B). Top axes give wall-clock time on one RTX 5090. }
    \label{fig:results:performance}
    \vspace{-10pt}
\end{figure}

The controller (Sect.~\ref{sec:methods:neural-controller}) was trained to minimize the per-window objective $\mathcal{L}$ (Sect.~\ref{sec:methods:gradient-computation}) summed over a batch of $B=256$ parallel windows (Sect.~\ref{sec:methods:episode-distribution}). In the single-agent setting we trained for 100 gradient steps and compared four optimizers: Adam \citep{adamkingma}; momentum-free stochastic gradient descent (SGD); SGD-norm, which rescaled each step to unit norm; and SGD-layer, \edit{a diagnostic variant (Sect.~\ref{sec:results:gradient-analysis}),} which rescaled each parameter tensor's gradient so that its share of update energy matched its share of parameters. Multi-agent policies used Adam\edit{, the best-performing optimizer in the single-agent comparison (Sect.~\ref{sec:results:single-agent-loco-manip}; Figs.~\ref{fig:results:performance},~\ref{fig:appendix:seed-scoring-rate}}). The cooperative pair was trained for 600 steps. In the competitive setting, the pair was initialized from the pretrained cooperative policy and frozen while a defender was trained from scratch for 500 steps; the pair was then fine-tuned for 300 steps against the frozen defender. Learning rates followed a cosine schedule with 5\% linear warmup and decay to 1\% of the initial value. \edit{Initial values for each optimizer were} selected by sweep in the single-agent setting and reused elsewhere. The fine-tuned pair was the only exception---it used a 20\% warmup and a manually tuned initial learning rate. Throughout, Adam used $\beta_1 = 0.85$, $\beta_2 = 0.95$ and L2 weight decay of $10^{-6}$ was applied. All simulation and optimization ran on one GeForce RTX 5090 GPU. See Appendix~\ref{sec:appendix:optimizer-details} for additional details.

\section{Results}
\label{sec:results}
\edit{Results follow the contributions stated in Section~\ref{sec:intro}: Section~\ref{sec:results:single-agent-loco-manip} demonstrates single-agent loco-manipulation with bare analytic policy gradients, across optimizers and morphologies; Section~\ref{sec:results:gradient-analysis} characterizes the gradients underlying this result; and Section~\ref{sec:results:multi-agent} demonstrates cooperative and competitive multi-agent learning in the same environment.}

\subsection{Single-agent loco-manipulation}
\label{sec:results:single-agent-loco-manip}
Loco-manipulation performance of a quadruped was measured by drawing a fixed evaluation set of 500 episodes from $\Psi$ (Sect.~\ref{sec:methods:episode-distribution}) with robots initialized at rest and a 30~s cap (non-limiting; Fig.~\ref{fig:appendix:performance-time}). Every fifth gradient step, we measured scoring rate (the fraction of episodes ending in a goal), final ball–goal distance, time to first contact over episodes with contact, and time to goal over scoring episodes. In Figure~\ref{fig:results:performance}, we report the mean of each measure ($\pm$ standard error) over 20 seeds---random initializations of the policy and episode sampler---for optimizers Adam, SGD-layer, SGD-norm, and SGD (Sect.~\ref{sec:methods:optimization}). Locomotion was learned first, \edit{similarly} by all optimizers---average time to contact \edit{fell to 6--8~s} within 20 gradient steps \edit{and continued to 3.4--5.2~s by step 100} (Fig.~\ref{fig:results:performance}C). Manipulation followed with the final ball--goal distance rising initially, coincident with robots arriving at the ball and knocking it aimlessly, then falling with the optimizers settling into two groups: Adam with SGD-layer at $\approx 0.5$~m and SGD-norm with vanilla SGD at $\approx 1.3$~m (Fig.~\ref{fig:results:performance}B). The scoring rate (Fig.~\ref{fig:results:performance}A) separated along the same lines with Adam, SGD-layer, SGD-norm, SGD achieving final performance of $0.84 \pm 0.05$, $0.81 \pm 0.04$, $0.57 \pm 0.07$, $0.53 \pm 0.07$, respectively. Per-seed scoring-rate trajectories (Fig.~\ref{fig:appendix:seed-scoring-rate}) illustrate that the performance gap stems from reliability: the four optimizers, in the same order, scored above 80\% in 16, 11, 5, and 5 of 20 seeds. Meanwhile, similar convergence in the time to goal measure (Fig.~\ref{fig:results:performance}D) indicates that optimizers differed primarily in how often they scored, not how quickly. Each training run completed in 100 gradient steps or approximately 48~s of wall-clock time. \edit{Under Adam, performance depended strongly on window length: when the gradient horizon was shorter than about one gait cycle the policy collapsed to inaction, and with intermediate windows (250 steps) policies reached the ball as quickly as the baseline (2.97 vs. 3.42~s) but scored far less often (0.52 vs. 0.84; Appx.~\ref{window-length-sweep}).} A hexapod and a biped trained with Adam using the same hyperparameters also learned to score within 100 gradient steps, reaching  $0.73 \pm 0.13$ and $0.92 \pm 0.06$ scoring rates, respectively (5 seeds; Fig.~\ref{fig:appendix:other-morphologies}). Evaluation sets for the three morphologies were drawn independently from $\Psi$ (Sect.~\ref{sec:methods:episode-distribution}), differing only in minimum separation constraints that scale with body size. In Figure~\ref{fig:results:trajectories}A--E, we show the quadruped's behavioral trajectories, computed using the final checkpoint of one Adam run on five evaluation episodes. 

\edit{To provide a performance baseline for single-agent results, we tested whether a zeroth-order \mbox{REINFORCE} estimator could serve as a drop-in replacement for the analytic gradient, with all other training settings unchanged. Even when provided roughly $700\times$ the simulation budget during training, no policy ever touched the ball (Appx.~\ref{reinforce-baseline}). The failure is expected from the estimator's variance, which scales with action dimension, here 1538. The window horizon $H=500$ may also compound the estimator's cost because the performance credited to each action also reflects the roughly 100 other policy invocations in the window. Variance reduction, such as low-dimensional exploration noise, may improve the sample efficiency of a zeroth-order estimator, though the per-actuation credit assignment of the analytic gradient is a structural advantage we expect to persist at this action dimension.}

\subsection{Gradient analysis}
\label{sec:results:gradient-analysis}
Analyses in this section use the single-agent quadruped at $B=256$ unless stated otherwise. Batch-gradient energy (Fig.~\ref{fig:appendix:batch-gradient}) and each layer's share of it (Fig.~\ref{fig:appendix:gradient-layer-share}) were logged in the training runs of Sect.~\ref{sec:results:single-agent-loco-manip}. All other gradient statistics come from additional runs that recorded per-window gradients at every step: ten seeds for Adam and one per SGD variant.

\begin{figure}[t!]
    \centering
    \includegraphics[width=\textwidth]{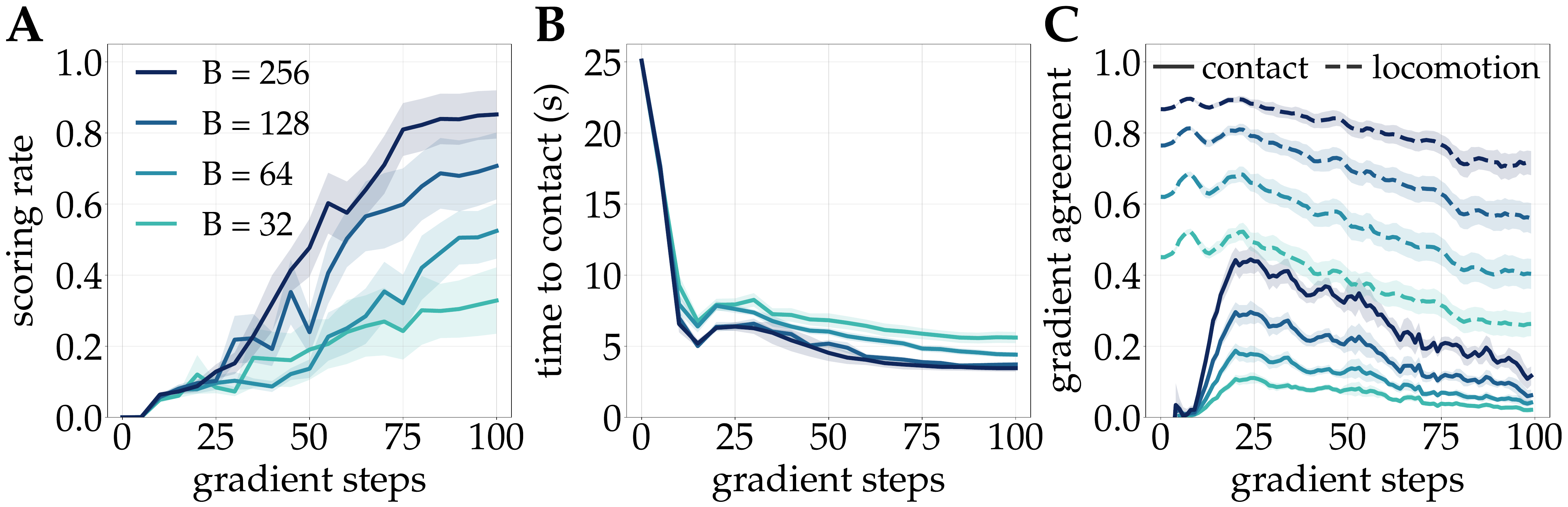}
    \vspace{-18pt}
    \caption{\textbf{Batch sweep.} Training with Adam at batch sizes $B \in \{32, 64, 128, 256\}$ over 10 seeds, each evaluated as in Section~\ref{sec:results:single-agent-loco-manip}. \edit{Under a fixed number of gradient updates,} scoring rate (\textbf{A}) rose monotonically with $B$ while locomotion (\textbf{B}) was learned at every $B$, suggesting the task performance gap reflects manipulation. (\textbf{C}) Gradient agreement---cosine similarity between the contact (solid) or locomotion (dashed) aggregates of two disjoint $B/2$-window subsets, drawn at each step of ten separate $B=256$ runs to isolate the effect of batch size from variation in training trajectory. Aggregated locomotion gradients agreed substantially even at the smallest $B$; contact gradients agreed relatively weakly, and only when aggregated over a hundred or more windows. All curves show mean $\pm$ standard error over seeds. Those in C are smoothed with a 5-step centered moving average.}
    \label{fig:results:batch-sweep}
    \vspace{-10pt}
\end{figure}

\paragraph{Contact gradients are large and incoherent.} Per-window gradient energy---squared L2 norm---rose sharply with the fraction of window steps in which the robot touched the ball: windows in sustained contact ($> 5\%$ of steps) exhibited $\approx 10$--$80\times$ the energy of no-contact windows across all optimizers (Fig.~\ref{fig:appendix:gradient-contact}). Batch-aggregate gradient energy rose by 1.5--2.5 orders of magnitude early in training---coincident with the rise in contact frequency as locomotion was learned---and then plateaued (Fig.~\ref{fig:appendix:batch-gradient}). Within a batch, gradients were largely misaligned---under Adam, the mean pairwise cosine similarity across all gradient steps was 0.02 overall, 0.09 among no-contact (locomotion) windows, 0.01 among contact windows, and $-0.01$ between locomotion and contact windows. \edit{To test whether learning rate annealing (Sect.~\ref{sec:methods:optimization}) mitigated the effect of these gradient properties, we replaced it with a constant learning rate (Appx.~\ref{cosine-schedule-ablation}). Adam was unaffected, presumably owing to its per-coordinate adaptation, while every SGD variant declined and plain SGD collapsed, indicating that with a single global learning rate the annealed schedule played an important role in mediating gradient magnitude and variance.}

\paragraph{\edit{Gradient} aggregation recovers the manipulation signal.} To test the role of aggregation in producing a usable update from poorly aligned per-window gradients, we trained Adam for 10 seeds at batch sizes $B \in \{32, 64, 128, 256\}$. \edit{Under a fixed number of gradient updates}, final scoring rate rose monotonically with batch size, from $0.33 \pm 0.09$ at $B=32$ to $0.85 \pm 0.07$ at $B=256$ (Fig.~\ref{fig:results:batch-sweep}A), whereas locomotion was learned at every batch size, with relatively modest gain in time to contact from the smallest to the largest batch (Fig.~\ref{fig:results:batch-sweep}B).
To isolate the effect of aggregation from that of the training trajectory, we emulated each batch size using per-window gradients from the ten $B=256$ runs: at every training step we drew two disjoint subsets of $B/2$ windows (for each $B$), aggregated the contact and no-contact windows within each subset separately, and measured the cosine similarity between the two subsets' aggregates of each type, which we term gradient agreement (Fig.~\ref{fig:results:batch-sweep}C; mean $\pm$ standard error over runs). Locomotion agreement was substantial from the first step, even at $B=32$ (mean over training: 0.39), and roughly doubled at $B=256$ (0.81). Contact agreement rose from near zero as time to contact fell (Fig.~\ref{fig:results:batch-sweep}B), peaked near step 25, and declined steadily thereafter. Averaged over training it was near zero at $B=32$ (0.06), rose with batch size, but even at $B=256$ (0.27) remained below the locomotion agreement of the smallest batch. Locomotion agreement also declined after step 25, but more gradually. \edit{The fixed-update sweep (Fig.~\ref{fig:results:batch-sweep}), however, gave smaller batches fewer total simulation steps and a larger learning rate per sample. With a matched simulation budget and the learning rate scaled to batch size, every $B \le 128$ reached final scoring rates of 0.92--0.97, exceeding the 100-update $B=256$ baseline (Appx.~\ref{matched-sim-budget}). A reliable manipulation signal thus could be obtained by aggregating a sufficient number of per-window gradients, whether within a large batch or, consistent with the linear scaling rule \citep{goyal2017accurate}, across many smaller updates.}

\paragraph{Gradient energy is skewed across layers.} To probe the weaker performance of SGD and SGD-norm (Fig.~\ref{fig:results:performance}), we measured each layer's share of batch gradient energy (Fig.~\ref{fig:appendix:gradient-layer-share}). From initialization, energy was skewed relative to parameter count\edit{, with the action head receiving an order of magnitude less energy per parameter than the input layer.}
SGD and SGD-norm, with one learning rate across the network, followed this allocation, \edit{whereas Adam's per-coordinate normalization made its updates indifferent to it. To test whether the allocation explains the poor performance of SGD variants,}
we introduced SGD-layer, which, within each tensor, steps in the same direction as SGD-norm, rescaled to the tensor's parameter share, leaving the total step norm unchanged (Appx.~\ref{sec:appendix:optimizer-sgd-variants}). This reallocation alone raised the final scoring rate from 0.57\edit{$\pm 0.07$} to 0.81\edit{$\pm 0.04$}\edit{, within standard error of Adam’s ($0.84 \pm 0.05$) \edit{under the cosine schedule (Appx.~\ref{cosine-schedule-ablation})}. SGD-layer, however, was less reliable than Adam, with 11 of 20 seeds scoring above 80\% vs. Adam's 16}.

\subsection{Multi-agent}
\label{sec:results:multi-agent}

\paragraph{Cooperative pair.} As in Section~\ref{sec:results:single-agent-loco-manip}, a pair of quadrupeds---trained with a shared policy and objective---was evaluated on a fixed set of 500 episodes drawn from $\Psi$ with two robots (Fig.~\ref{fig:appendix:cooperative-performance}). On average (5 seeds), the pair scored in 94\% of episodes by step 300 and 99\% by step 600, and reached the ball in 1.73~s and the goal in 7.5~s, versus 3.42~s and 9.8~s for a single agent on the same field. The objective was indifferent to how or whether robots interacted, yet cooperation appeared to emerge---in the behavioral trajectories of Figure~\ref{fig:results:trajectories}F--J both robots participated and play resembled ``passing.'' 

\paragraph{Competitive setting.} A defender was trained from scratch against a frozen, pre-trained cooperative pair, and the pair was similarly evaluated on 500 held-out episodes. The trained defender reduced the pair's scoring rate from 0.98 to 0.38, while an untrained defender---stationary on the field---reduced it only to 0.97. The defender tended to transport the ball toward, and often beyond, the field boundary and then park its body between the ball and the pair. This behavior was consistent with the defender's objective to maximize transport loss $\mathcal{T}$, which outweighed the bounds penalty $\mathcal{B}$ tuned for the goal-scoring settings. By contrast, goals could only be scored from within the field, so the pair's objective---minimizing $\mathcal{T}$---aligned with $\mathcal{B}$ and produced delicate play near the boundary, exactly where the defender took the ball. The pair was unable to adapt: fine-tuning for 300 steps against the frozen defender recovered none of its lost performance. To remedy this, we modified the rules of the game to impose a hard boundary---a ball that crossed the boundary was placed back in the field near its exit at the next window boundary (within 1.5~s). Retraining the defender under this rule reduced the pair's scoring rate from 0.99 to 0.77, and with fine-tuning, the pair recovered to 0.89.

\section{Discussion}
\label{sec:discussion}

In this work we have demonstrated the use of bare analytic policy gradients for closed-loop, contact-rich loco-manipulation in soft robots (Figs.~\ref{fig:intro:teaser},~\ref{fig:results:trajectories}) with thousands of actuated springs (Fig.~\ref{fig:methods:soft-robot}), across multiple morphologies (Fig.~\ref{fig:appendix:other-morphologies}) and in multi-agent settings (Sect.~\ref{sec:results:multi-agent}; Figs.~\ref{fig:results:trajectories},~\ref{fig:appendix:cooperative-performance}). Training was fast, with single-agent policies requiring only 100 gradient steps, under a minute on a commodity GPU (Sect.~\ref{sec:results:single-agent-loco-manip}; Fig.~\ref{fig:results:performance}). It is surprising that our method---absent a learned critic, blend of zeroth-order estimates, or stochastic smoothing---worked. We observed misaligned contact gradients that exhibited up to two orders of magnitude spread in energy (Sect.~\ref{sec:results:gradient-analysis}; Figs.~\ref{fig:appendix:gradient-contact},~\ref{fig:appendix:batch-gradient}), yet \edit{sufficient aggregation of gradients---provided by large batches (Fig.~\ref{fig:results:batch-sweep}) or many small batch updates (Appx.~\ref{matched-sim-budget})---}yielded a usable signal. \edit{Window length was a prerequisite: below roughly one gait cycle no learning occurred (Appx.~\ref{window-length-sweep}).} The primary challenge to plain gradient descent was a skew in update energy across network layers (Fig.~\ref{fig:appendix:gradient-layer-share}). Both per-coordinate normalization (Adam) and per-layer rescaling by parameter share (SGD-layer) circumvented it, achieving high performance. \edit{The SGD variants also depended on the annealed learning-rate schedule, whereas Adam did not (Appx.~\ref{cosine-schedule-ablation}). 
}

This work was not without limitations. Most notably, simulated robots were not transferred to reality. Soft quadrupeds have been realized
with cable-driven \citep{bern2019trajectory}
and pneumatic \citep{drotman2021electronics}
actuators; however, transferring closed-loop loco-manipulation policies to such platforms remains an open problem. Simulation results were themselves limited to a single, penalty-based contact model, and whether our findings generalize to hard, complementarity-based contact is untested. Similarly, we studied one physical model of robot and ball---mass-spring bodies and a rigid sphere---and a simple controller architecture. \edit{The number of agents trained simultaneously is limited by GPU memory, since reverse-mode differentiation stores every window state, though gradient checkpointing would relax this constraint at the expense of additional compute.} Our gradient analysis was  descriptive: we did not mechanistically characterize the source of gradient magnitude variation, misalignment, or layer-wise skew. Future work could investigate how varying the system's stiffness \edit{or damping} alters gradients, and whether the skew was architectural or arose from high-dimensional soft-body dynamics. \edit{Finally, we did not compare against critic-based short-horizon methods such as that of~\citet{xu2021accelerated} in our environment. Although our setting is more complex in body, action dimension, and task, rigid-body dynamics pose difficulties of their own for first-order methods, and a detailed understanding of when analytic gradients suffice and when a critic is required remains to be established. 
}

Future directions also include brain--body co-design, made tractable here by the speed of policy training: at under a minute per policy, morphology could be searched in an outer evolutionary loop. The differentiable simulator also exposes gradients with respect to body parameters, so morphology and control could be optimized jointly by descent instead. Promising emergent behavior in the multi-agent settings may motivate training larger \edit{and mixed-morphology} teams\edit{---the latter controlled, for example, by a single morphology-agnostic network \citep{strgar2026accelerated}.} \edit{Alternative multi-agent control formulations---such as a joint network that outputs all cooperating robots’ actions, in place of the per-robot shared network used here---also remain to be compared under analytic gradients.} Our system also opens the door to the application of differentiable-game methods, which optimize agents simultaneously rather than by turn-taking, in embodied \edit{AI and} contact-rich robotics. 


\section*{Acknowledgments}

This research was supported by
NSF awards 2331581 and 2440412,
and TWCF award 20650.

\bibliography{main}

@article{cheney2018scalable,
  title={Scalable co-optimization of morphology and control in embodied machines},
  author={Cheney, Nick and Bongard, Josh and SunSpiral, Vytas and Lipson, Hod},
  journal={Journal of The Royal Society Interface},
  volume={15},
  number={143},
  pages={20170937},
  year={2018},
  publisher={The Royal Society},
  nurl={https://doi.org/10.1098/rsif.2017.0937}
}

@inproceedings{georgiev2024adaptive,
  title={Adaptive Horizon Actor-Critic for Policy Learning in Contact-Rich Differentiable Simulation}, 
  author={Georgiev, Ignat and Srinivasan, Krishnan and Xu, Jie and Heiden, Eric and Garg, Animesh},
  booktitle={Proceedings of the International Conference on Machine Learning (ICML)},
  year={2024}
}

@inproceedings{wang2023diffusebot,
 author = {Wang, Tsun-Hsuan Johnson and Zheng, Juntian and Ma, Pingchuan and Du, Yilun and Kim, Byungchul and Spielberg, Andrew and Tenenbaum, Josh and Gan, Chuang and Rus, Daniela},
 booktitle = {Advances in Neural Information Processing Systems (NeurIPS)},
 pages = {44398--44423},
 title = {DiffuseBot: Breeding Soft Robots With Physics-Augmented Generative Diffusion Models},
 volume = {36},
 year = {2023}
}

@inproceedings{strgar2024evolution,
title={Evolution and learning in differentiable robots},
author={Luke Strgar and David Matthews and Tyler Hummer and Sam Kriegman},
booktitle={Robotics: Science and Systems (RSS)},
year={2024},
ndoi={10.15607/RSS.2024.XX.100}
}

@inproceedings{strgar2026accelerated,
title={Accelerated co-design of robots through morphological pretraining},
author={Strgar, Luke and Kriegman, Sam},
booktitle={Proceedings of the International Conference on Learning Representations (ICLR)},
year={2026},
nurl={https://openreview.net/forum?id=WVliGyFwZv}
}

@inproceedings{hu2019chainqueen,
  title={ChainQueen: A real-time differentiable physical simulator for soft robotics},
  author={Hu, Yuanming and Liu, Jiancheng and Spielberg, Andrew and Tenenbaum, Joshua B and Freeman, William T and Wu, Jiajun and Rus, Daniela and Matusik, Wojciech},
  booktitle={Proceedings of the International Conference on Robotics and Automation (ICRA)},
  pages={6265--6271},
  year={2019}
}

@article{hu2019difftaichi,
  title={DiffTaichi: Differentiable Programming for Physical Simulation},
  author={Hu, Yuanming and Anderson, Luke and Li, Tzu-Mao and Sun, Qi and Carr, Nathan and Ragan-Kelley, Jonathan and Durand, Fr{\'e}do},
  journal={Proceedings of the International Conference on Learning Representations (ICLR)},
  year={2020}
}

@article{hu2019taichi,
author = {Hu, Yuanming and Li, Tzu-Mao and Anderson, Luke and Ragan-Kelley, Jonathan and Durand, Fr{\'e}do},
title = {Taichi: a language for high-performance computation on spatially sparse data structures},
year = {2019},
volume = {38},
number = {6},
journal = {ACM Transactions on Graphics}
}

@article{eldarfps,
author={Eldar, Yuval and Lindenbaum, Michael and Porat, Moshe and Zeevi, Yehoshua Y},
journal={IEEE Transactions on Image Processing}, 
title={The farthest point strategy for progressive image sampling}, 
year={1997},
volume={6},
number={9},
pages={1305-1315}
}

@inproceedings{adamkingma,
author= {Diederik P. Kingma and Jimmy Ba},
title= {Adam: {A} Method for Stochastic Optimization},
booktitle= {Proceedings of the International Conference on Learning Representations (ICLR)},
year= {2015},
}

@inproceedings{xu2021accelerated,
    title={Accelerated Policy Learning with Parallel Differentiable Simulation},
    author={Xu, Jie and Makoviychuk, Viktor and Narang, Yashraj and Ramos, Fabio and Matusik, Wojciech and Garg, Animesh and Macklin, Miles},
    booktitle={Proceedings of the International Conference on Learning Representations (ICLR)},
    year={2021}
}

@article{hiller2012automatic,
  title={Automatic Design and Manufacture of Soft Robots},
  author={Hiller, Jonathan and Lipson, Hod},
  journal={IEEE Transactions on Robotics},
  volume={28},
  number={2},
  pages={457--466},
  year={2012},
  nurl={https://doi.org/10.1109/TRO.2011.2172702}
}

@article{ma2021diffaqua,
  title={Diffaqua: A differentiable computational design pipeline for soft underwater swimmers with shape interpolation},
  author={Ma, Pingchuan and Du, Tao and Zhang, John Z and Wu, Kui and Spielberg, Andrew and Katzschmann, Robert K and Matusik, Wojciech},
  journal={ACM Transactions on Graphics (TOG)},
  volume={40},
  number={4},
  pages={1--14},
  year={2021}
}

@article{kriegman2020xenobots,
   author={Kriegman, Sam and Blackiston, Douglas and Levin, Michael and Bongard, Josh},
   title={A scalable pipeline for designing reconfigurable organisms},
   volume={117},
   number={4},
   pages={1853--1859},
   year={2020},
   nurl={https://doi.org/10.1073/pnas.1910837117},
   journal={Proceedings of the National Academy of Sciences}
}

@inproceedings{bhatia2021evolution,
  title={Evolution gym: A large-scale benchmark for evolving soft robots},
  author={Bhatia, Jagdeep and Jackson, Holly and Tian, Yunsheng and Xu, Jie and Matusik, Wojciech},
  booktitle={Advances in Neural Information Processing Systems (NeurIPS)},
  volume={34},
  pages={2201--2214},
  year={2021}
}

@inproceedings{cheney2013unshackling,
  title={Unshackling Evolution: Evolving Soft Robots With Multiple Materials and a Powerful Generative Encoding},
  author={Cheney, Nick and MacCurdy, Robert and Clune, Jeff and Lipson, Hod},
  Booktitle={Proceedings of the Genetic and Evolutionary Computation Conference (GECCO)},
  pages={167--174},
  year={2013}
}

@article{ijspeert2008central,
  title={Central pattern generators for locomotion control in animals and robots: {A} review},
  author={Ijspeert, Auke Jan},
  journal={Neural Networks},
  volume={21},
  number={4},
  pages={642--653},
  year={2008}
}

@inproceedings{freeman2021brax,
title={Brax - A Differentiable Physics Engine for Large Scale Rigid Body Simulation},
author={C. Daniel Freeman and Erik Frey and Anton Raichuk and Sertan Girgin and Igor Mordatch and Olivier Bachem},
booktitle={Neural Information Processing Systems (NeurIPS)},
year={2021},
nurl={https://openreview.net/forum?id=VdvDlnnjzIN}
}

@article{kim2013soft,
  title={Soft robotics: a bioinspired evolution in robotics},
  author={Kim, Sangbae and Laschi, Cecilia and Trimmer, Barry},
  journal={Trends in Biotechnology},
  volume={31},
  number={5},
  pages={287--294},
  year={2013}
}

@article{rus2015design,
  title={Design, fabrication and control of soft robots},
  author={Rus, Daniela and Tolley, Michael T},
  journal={Nature},
  volume={521},
  number={7553},
  pages={467--475},
  year={2015}
}

@article{pfeifer2012challenges,
  title={The Challenges Ahead for Bio-Inspired `Soft' Robotics},
  author={Pfeifer, Rolf and Lungarella, Max and Iida, Fumiya},
  journal={Communications of the ACM},
  volume={55},
  number={11},
  pages={76--87},
  year={2012}
}

@article{cianchetti2018biomedical,
  title={Biomedical applications of soft robotics},
  author={Cianchetti, Matteo and Laschi, Cecilia and Menciassi, Arianna and Dario, Paolo},
  journal={Nature Reviews Materials},
  volume={3},
  number={6},
  pages={143--153},
  year={2018}
}

@article{kier1985tongues,
  title={Tongues, tentacles and trunks: the biomechanics of movement in muscular-hydrostats},
  author={Kier, William M and Smith, Kathleen K},
  journal={Zoological Journal of the Linnean Society},
  volume={83},
  number={4},
  pages={307--324},
  year={1985}
}

@inproceedings{xing2024stabilizing,
    title={Stabilizing Reinforcement Learning in Differentiable Multiphysics Simulation},
    author={Eliot Xing and Vernon Luk and Jean Oh},
    booktitle={Proceedings of the International Conference on Learning Representations (ICLR)},
    year={2025}
}

@article{sato2025computational,
  title={Computational co-design of structure and feedback controller for locomoting soft robots},
  author={Sato, Yuki and Yuhn, Changyoung and Kobayashi, Hiroki and Kawamoto, Atsushi and Nomura, Tsuyoshi},
  journal={Structural and Multidisciplinary Optimization},
  volume={68},
  number={9},
  pages={185},
  year={2025}
}

@inproceedings{suh2022differentiable,
  title={Do differentiable simulators give better policy gradients?},
  author={Suh, Hyung Ju and Simchowitz, Max and Zhang, Kaiqing and Tedrake, Russ},
  booktitle={Proceedings of the International Conference on Machine Learning (ICML)},
  year={2022}
}

@article{mohamed2020montecarlo,
  author={Shakir Mohamed and Mihaela Rosca and Michael Figurnov and Andriy Mnih},
  title={Monte Carlo Gradient Estimation in Machine Learning},
  journal={Journal of Machine Learning Research},
  year={2020},
  volume={21},
  number={132},
  pages={1--62},
}

@inproceedings{schumacher2023deprl,
title={{DEP}-{RL}: Embodied Exploration for Reinforcement Learning in Overactuated and Musculoskeletal Systems},
author={Pierre Schumacher and Daniel Haeufle and Dieter B{\"u}chler and Syn Schmitt and Georg Martius},
booktitle={Proceedings of the International Conference on Learning Representations (ICLR)},
year={2023},
}

@inproceedings{Xu-RSS-21, 
    AUTHOR    = {Jie Xu AND Tao Chen AND Lara Zlokapa AND Michael Foshey AND Wojciech Matusik AND Shinjiro Sueda AND Pulkit Agrawal}, 
    TITLE     = {An End-to-End Differentiable Framework for Contact-Aware Robot Design}, 
    BOOKTITLE = {Robotics: Science and Systems (RSS)}, 
    YEAR      = {2021},
    NDOI       = {10.15607/RSS.2021.XVII.008} 
}

@article{lee2019scalable,
  title={Scalable muscle-actuated human simulation and control},
  author={Lee, Seunghwan and Park, Moonseok and Lee, Kyoungmin and Lee, Jehee},
  journal={ACM Transactions On Graphics (TOG)},
  volume={38},
  number={4},
  pages={1--13},
  year={2019},
  publisher={ACM New York, NY, USA}
}

@inproceedings{antonova2023rethinking,
  title = 	 {Rethinking Optimization with Differentiable Simulation from a Global Perspective},
  author =       {Antonova, Rika and Yang, Jingyun and Jatavallabhula, Krishna Murthy and Bohg, Jeannette},
  booktitle = 	 {Proceedings of the Conference on Robot Learning (CoRL)},
  pages = 	 {276--286},
  year = 	 {2023}
}

@ARTICLE{newburry2024reviewdiffsim,
  author={Newbury, Rhys and Collins, Jack and He, Kerry and Pan, Jiahe and Posner, Ingmar and Howard, David and Cosgun, Akansel},
  journal={IEEE Access}, 
  title={A Review of Differentiable Simulators}, 
  year={2024},
  volume={12},
  number={},
  pages={97581-97604}
}

@InProceedings{mora2021pods,
  title = 	 {PODS: Policy Optimization via Differentiable Simulation},
  author =       {Mora, Miguel Angel Zamora and Peychev, Momchil and Ha, Sehoon and Vechev, Martin and Coros, Stelian},
  booktitle = 	 {Proceedings of the International Conference on Machine Learning (ICML)},
  pages = 	 {7805--7817},
  year = 	 {2021}
}

@article{metz2021gradients,
  title={Gradients are not all you need},
  author={Metz, Luke and Freeman, C Daniel and Schoenholz, Samuel S and Kachman, Tal},
  journal={arXiv preprint arXiv:2111.05803},
  year={2021}
}

@inproceedings{huang2021plasticinelab,
title={PlasticineLab: A Soft-Body Manipulation Benchmark with Differentiable Physics},
author={Zhiao Huang and Yuanming Hu and Tao Du and Siyuan Zhou and Hao Su and Joshua B. Tenenbaum and Chuang Gan},
booktitle={Proceedings of the International Conference on Learning Representations (ICLR)},
year={2021},
nurl={https://openreview.net/forum?id=xCcdBRQEDW}
}

@inproceedings{qiao2021differentiable,
  title={Differentiable simulation of soft multi-body systems},
  author={Qiao, Yiling and Liang, Junbang and Koltun, Vladlen and Lin, Ming},
  booktitle={Advances in Neural Information Processing Systems (NeurIPS)},
  volume={34},
  pages={17123--17135},
  year={2021}
}

@article{zhang2025learning,
  title={Learning vision-based agile flight via differentiable physics},
  author={Zhang, Yuang and Hu, Yu and Song, Yunlong and Zou, Danping and Lin, Weiyao},
  journal={Nature Machine Intelligence},
  volume={7},
  number={6},
  pages={954--966},
  year={2025}
}

@inproceedings{bern2019trajectory,
  title={Trajectory Optimization for Cable-Driven Soft Robot Locomotion.},
  author={Bern, James M and Banzet, Pol and Poranne, Roi and Coros, Stelian},
  booktitle={Robotics: Science and Systems (RSS)},
  year={2019}
}

@article{drotman2021electronics,
  title={Electronics-free pneumatic circuits for controlling soft-legged robots},
  author={Drotman, Dylan and Jadhav, Saurabh and Sharp, David and Chan, Christian and Tolley, Michael T},
  journal={Science Robotics},
  volume={6},
  number={51},
  pages={eaay2627},
  year={2021}
}

@article{kuroki2023collective,
  title={Collective Intelligence for {2D} Push Manipulations With Mobile Robots},
  author={Kuroki, So and Matsushima, Tatsuya and Arima, Jumpei and Furuta, Hiroki and Matsuo, Yutaka and Gu, Shixiang Shane and Tang, Yujin},
  journal={IEEE Robotics and Automation Letters},
  year={2023},
  publisher={IEEE}
}

@article{goyal2017accurate,
  title={Accurate, Large Minibatch {SGD}: Training {ImageNet} in 1 hour},
  author={Goyal, Priya and Doll{\'a}r, Piotr and Girshick, Ross and Noordhuis, Pieter and Wesolowski, Lukasz and Kyrola, Aapo and Tulloch, Andrew and Jia, Yangqing and He, Kaiming},
  journal={arXiv preprint arXiv:1706.02677},
  year={2017}
}
\bibliographystyle{iclr2027_conference}

\clearpage
\appendix
\section{Appendix}

\subsection{Additional methods}

\subsubsection{Figures}
\vspace*{\fill}
\begin{figure}[H]
  \centering
  \includegraphics[width=2.4in]{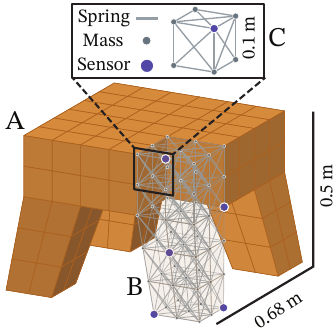}
  \caption{\textbf{Soft robot composition.} A quadrupedal soft robot morphology (\textbf{A}), shown in its \emph{rest pose}, was modeled as a voxel-based mass-spring lattice (\textbf{B}). Each voxel (\textbf{C}) comprised eight corner masses linked by edge and face-diagonal springs. Thirty-two sensors, positioned across masses by farthest point sampling, provided egocentric task observations (Sect.~\ref{sec:methods:neural-controller}). The quadruped contained 255 masses and 1,538 actuated springs; the biped, 156 and 929; the hexapod, 393 and 2,420.}
  \label{fig:methods:soft-robot}
\end{figure}
\vspace*{\fill}

\clearpage
\subsubsection{Controller details}
\label{sec:appendix:controller-details}

\paragraph{Initialization}
\label{sec:appendix:controller-initialization}

\edit{Hidden and output layer} weights were initialized from a Kaiming normal distribution (fan-in mode) with gain $g = \sqrt{2}$, except $g = 1$ for the final layer. \edit{The input layer was drawn per observation group---each sensor field, the range scalars, the velocity scalars, and the clock signals---so that each group contributed equally to pre-activation variance}. Layer-normalization weights were initialized to 1 and all layer biases to 0. In the competitive setting, when fine-tuning the pretrained cooperative pair, the input layer was expanded to accommodate observations of the defender. Corresponding weights were initialized to zero so that initial behavior was identical to that of the unmodified network. 

\paragraph{Observations}
\label{sec:appendix:controller-observations}
The complete set of network observations is provided in Table~\ref{table:appendix:observations}. 
\vspace{-8pt}

\begin{table}[h]
\centering
\vspace{10pt}
\small
\renewcommand{\arraystretch}{1.2}
\begin{tabular}{|l|c|c|}
\hline
\textbf{Input} & \textbf{Dim} & \textbf{Settings} \\
\hline
\multicolumn{3}{|l|}{\textbf{Sensor distances} --- Per-sensor 3D range to the
listed target. Mean-centered within each target group} \\
\multicolumn{3}{|l|}{\phantom{\textbf{Sensor distances} ---} and normalized by
the mean XY distance of the sensors from their centroid.} \\
\hline
\quad ball          & 32 & S, C, K, D \\ \hline
\quad goal          & 32 & S, C, K, D \\ \hline
\quad teammate      & 32 & C, K       \\ \hline
\quad opponent(s)   & 32 (64) & K, (D) \\ \hline
\quad field center  & 32 & S, C, K, D \\ \hline
\multicolumn{3}{|l|}{\textbf{Ranges} --- Center-of-mass XY distance between
the named pair. Normalized by the field radius, 3.5~m.} \\
\hline
\quad robot--ball         & 1 & S, C, K, D \\ \hline
\quad ball--goal          & 1 & S, C, K, D \\ \hline
\quad robot--field-center & 1 & S, C, K, D \\ \hline
\quad robot--teammate     & 1 & C, K \\ \hline
\quad teammate--ball      & 1 & C, K \\ \hline
\quad teammate--goal      & 1 & C, K \\ \hline
\quad robot--opponent(s)      & 1 (2) & K, (D) \\ \hline
\quad opponent--ball(s)      & 1 (2) & K, (D) \\ \hline
\quad opponent--goal(s)      & 1 (2) & K, (D) \\ \hline
\multicolumn{3}{|l|}{\textbf{Velocities} --- Closing and bearing rates among
task objects, and the robot's speed. Normalized} \\
\multicolumn{3}{|l|}{\phantom{\textbf{Velocities} ---}  by 2~m/s
(linear) and 2~rad/s (angular).} \\
\hline
\quad robot--ball closing rate  & 1 & S, C, K, D \\ \hline
\quad robot--ball bearing rate  & 1 & S, C, K, D \\ \hline
\quad ball--goal closing rate   & 1 & S, C, K, D \\ \hline
\quad teammate--ball closing rate & 1 & C, K \\ \hline
\quad opponent(s)--ball closing rate & 1 (2) & K, (D) \\ \hline
\quad robot center-of-mass XY speed & 1 & S, C, K, D \\ \hline
\multicolumn{3}{|l|}{\textbf{Clock} --- Sinusoidal gait reference:
$\sin(\omega t + 2\pi k/10)$, $k = 0,\ldots,9$, $\omega = 15$~rad/s. Teammate robots'} \\
\multicolumn{3}{|l|}{\phantom{\textbf{Clock} ---} (C, K)
clocks in antiphase. Unnormalized.} \\
\hline
\quad clock signals & 10 & S, C, K, D \\ \hline
\multicolumn{1}{|l|}{\textbf{Total input dimension}}
& \multicolumn{2}{l|}{S: 113 \quad C: 149 \quad K: 185 \quad D: 185} \\
\hline
\end{tabular}
\caption{\textbf{Network observations.} The ``Settings'' column indicates presence of each input in the single-agent (S), cooperative multi-agent (C),
competitive goal-scoring pair (K), and competitive defender (D) networks.}
\label{table:appendix:observations}
\end{table}

\clearpage
\subsubsection{Optimizer details}
\label{sec:appendix:optimizer-details}

\paragraph{SGD variants}
\label{sec:appendix:optimizer-sgd-variants}
Let $g = \nabla_\theta \mathcal{L}$ and $\eta$ the learning rate. SGD-norm computes the following update:
\[
\Delta\theta = -\eta\, \frac{g}{\|g\|_2}.
\]

SGD-layer partitions $\theta$ into its parameter tensors $\theta_t$---each weight matrix, bias, and layer-normalization gain and shift separately---with $d_t$ parameters each \big($\sum_t d_t = d$\big) and computes
\[
\Delta\theta_t = -\eta\, \sqrt{\tfrac{d_t}{d}}\; \frac{g_t}{\|g_t\|_2}.
\]

Because each per-tensor direction $g_t/\|g_t\|_2$ has unit norm, the concatenated update has norm $\eta \sqrt{\sum_t d_t/d} = \eta \sqrt{1} = \eta$, matching SGD-norm's at the same learning rate (Tab.~\ref{table:appendix:lr-sweep}). The two optimizers differ only in how update energy is distributed across the network.

\paragraph{Learning-rate selection}
\label{sec:appendix:optimizer-learning-rate-selection}
Initial learning rates were first tuned by hand, then swept around those values in the single-agent setting. The learning rate with the highest evaluation performance (scoring rate) was selected and reused in the multi-agent settings, except when fine-tuning the cooperative pair's policy, which used an initial learning rate of $0.002$.
\vspace{-8pt}

\begin{table}[h]
\centering
\vspace{10pt}
\small
\renewcommand{\arraystretch}{1.2}
\begin{tabular}{|l|l|c|}
\hline
\textbf{Optimizer} & \textbf{Values swept} & \textbf{Selected} \\
\hline
Adam      & $0.002$, $0.007$, $0.02$ & $0.007$ \\ \hline
SGD       & $0.07$, $0.2$, $0.7$, $2$, $7$                          & $0.7$            \\ \hline
SGD-norm  & $1.5$, $3$, $6$                                         & $3$              \\ \hline
SGD-layer & $1.5$, $3$, $6$                                         & $3$              \\ \hline
\end{tabular}
\caption{\textbf{Initial learning rates.}}
\label{table:appendix:lr-sweep}
\end{table}

\paragraph{Gradient clipping} In the competitive setting networks were trained and fine-tuned with global gradient clipping set at 20. In all other settings, clipping was not applied. 

\clearpage
\subsection{Additional results}
\label{sec:appendix:additional-results}

\subsubsection{Figures}
\vspace*{\fill}
\begin{figure}[H]
    \centering
    \includegraphics[width=0.55\textwidth]{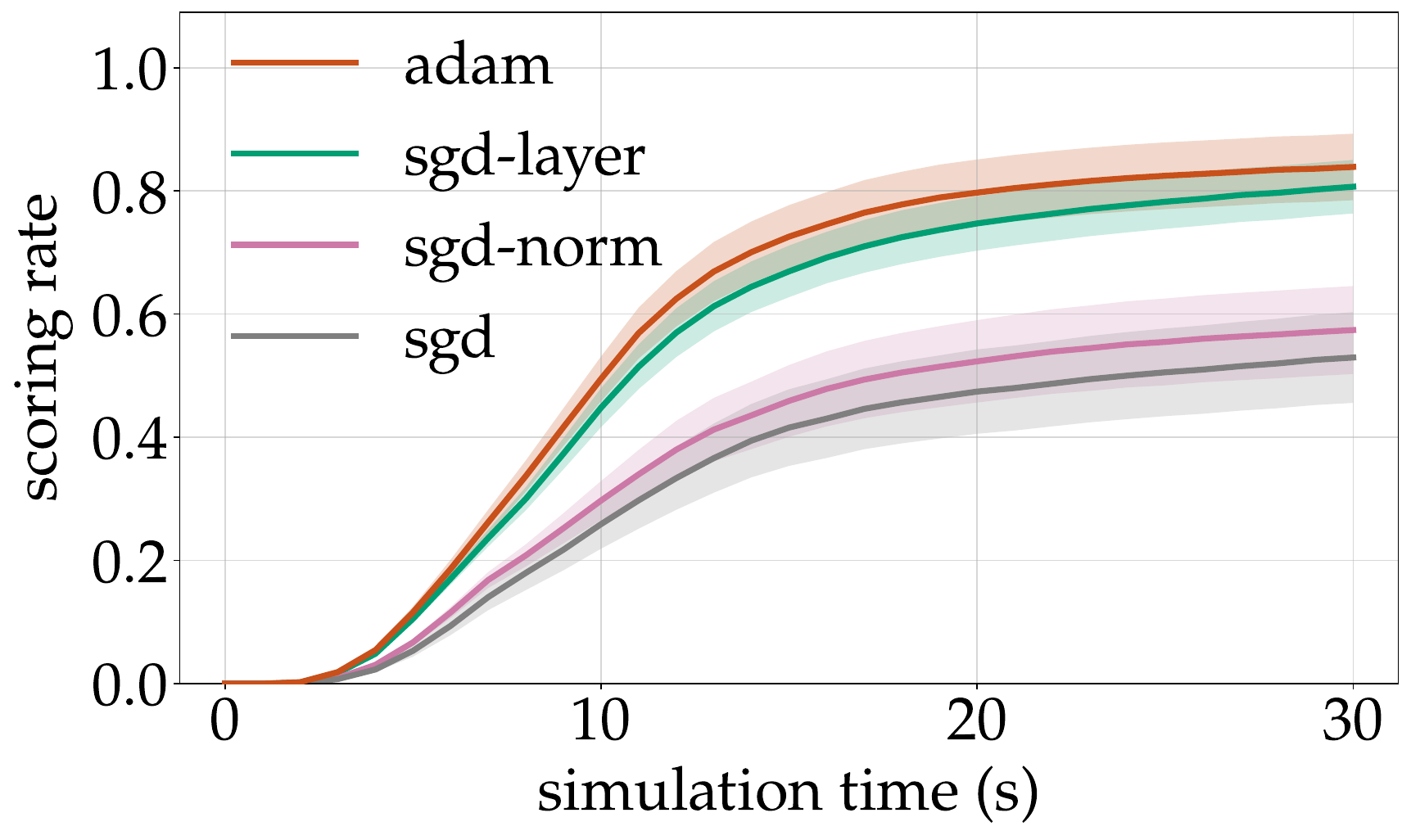}
    \caption{\textbf{Scoring rate over episode time.} Cumulative fraction of evaluation episodes ending in a goal (Sect.~\ref{sec:results:single-agent-loco-manip}; Fig.~\ref{fig:results:performance}A) as a function of simulation time, for the final policies trained by each optimizer (mean $\pm$ standard error over 20 seeds). Few additional goals accrued in the final 10~s of the 30~s cap.}
    \label{fig:appendix:performance-time}
\end{figure}

\vspace*{\fill}
\begin{figure}[H]
    \centering
    \includegraphics[width=\textwidth]{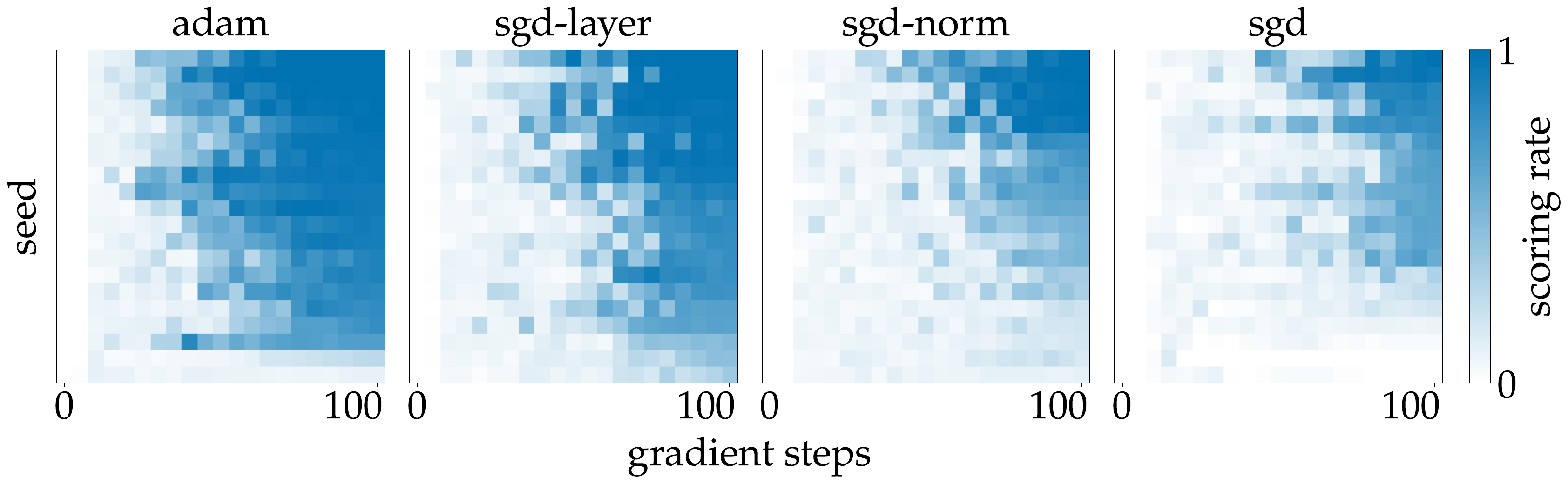}
    \caption{\textbf{Per-seed scoring rate.} Scoring rate over gradient steps for each of the 20 seeds in Figure~\ref{fig:results:performance}, sorted by final value within each optimizer. The gap between optimizers stems from reliability.}    \label{fig:appendix:seed-scoring-rate}
\end{figure}

\vspace*{\fill}

\clearpage

\vspace*{\fill}
\begin{figure}[!t]
    \centering
    \includegraphics[width=\textwidth]{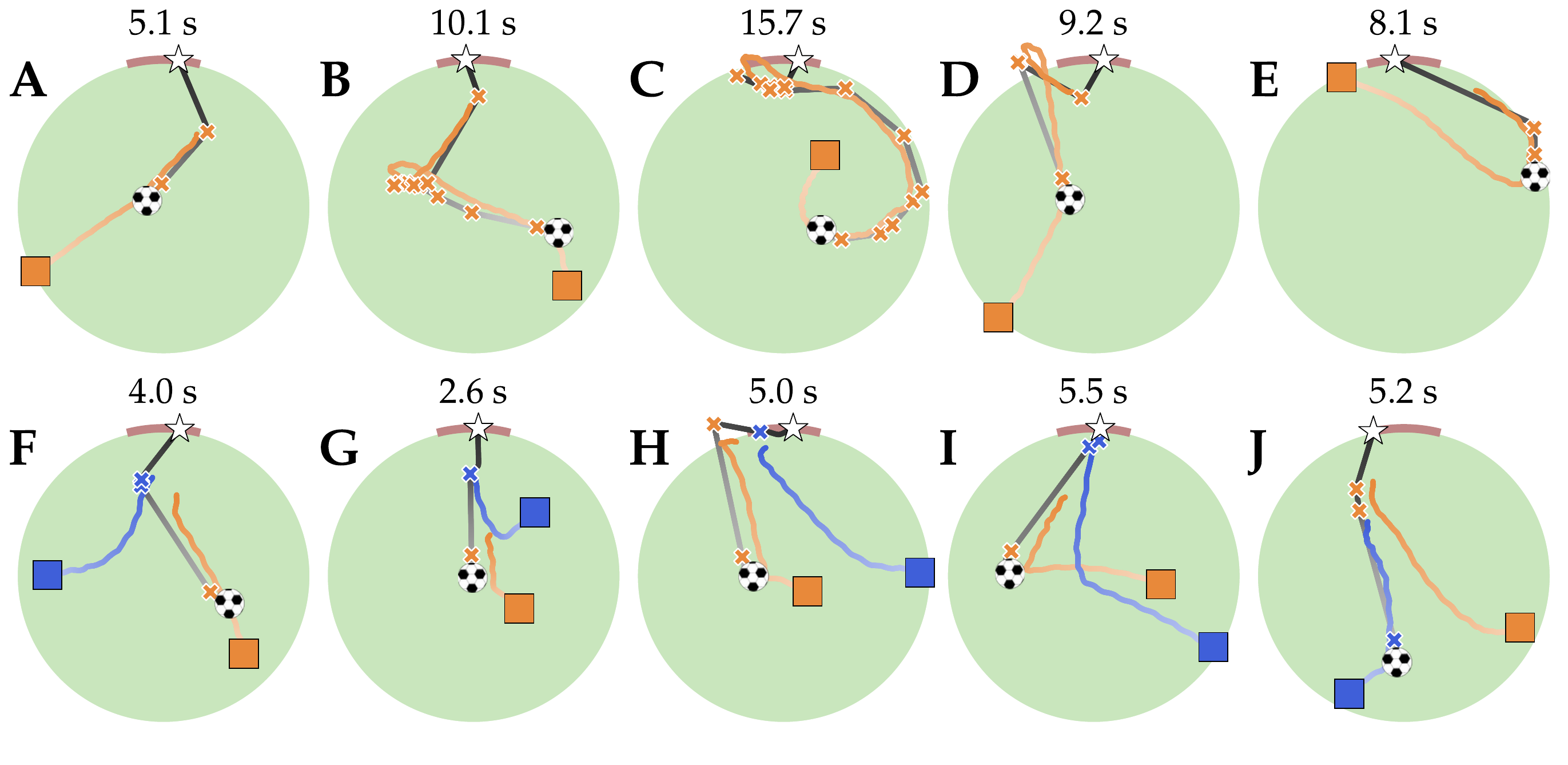}
    \caption{\textbf{Behavioral trajectories.} Evaluation episodes played by single-agent (\textbf{A}--\textbf{E}) and cooperative-pair (\textbf{F}--\textbf{J}) final policies. Each scene is rotated to place the goal (red arc) at the top. Squares mark robots' initial positions and the checkered icon the ball's. Traces show each robot's and the ball's center of mass, darkening over episode time. Crosses ($\times$) on the ball's trajectory mark robot--ball contacts, and the white star a goal. Time to goal is given above each panel. Behaviors range from a simple approach and kick (A) to multi-touch, cross-field dribbling (B, C), retrieval of missed shots (D), and dexterous handling of the ball near the boundary line (E). In pairs (F--J), the nearer robot struck the ball first and its teammate finished the play, collecting a ball played into its path or a shot that fell short or wide.}
    \label{fig:results:trajectories}
\end{figure}

\vspace*{\fill}
\begin{figure}[H]
    \centering
\includegraphics[width=0.55\textwidth]{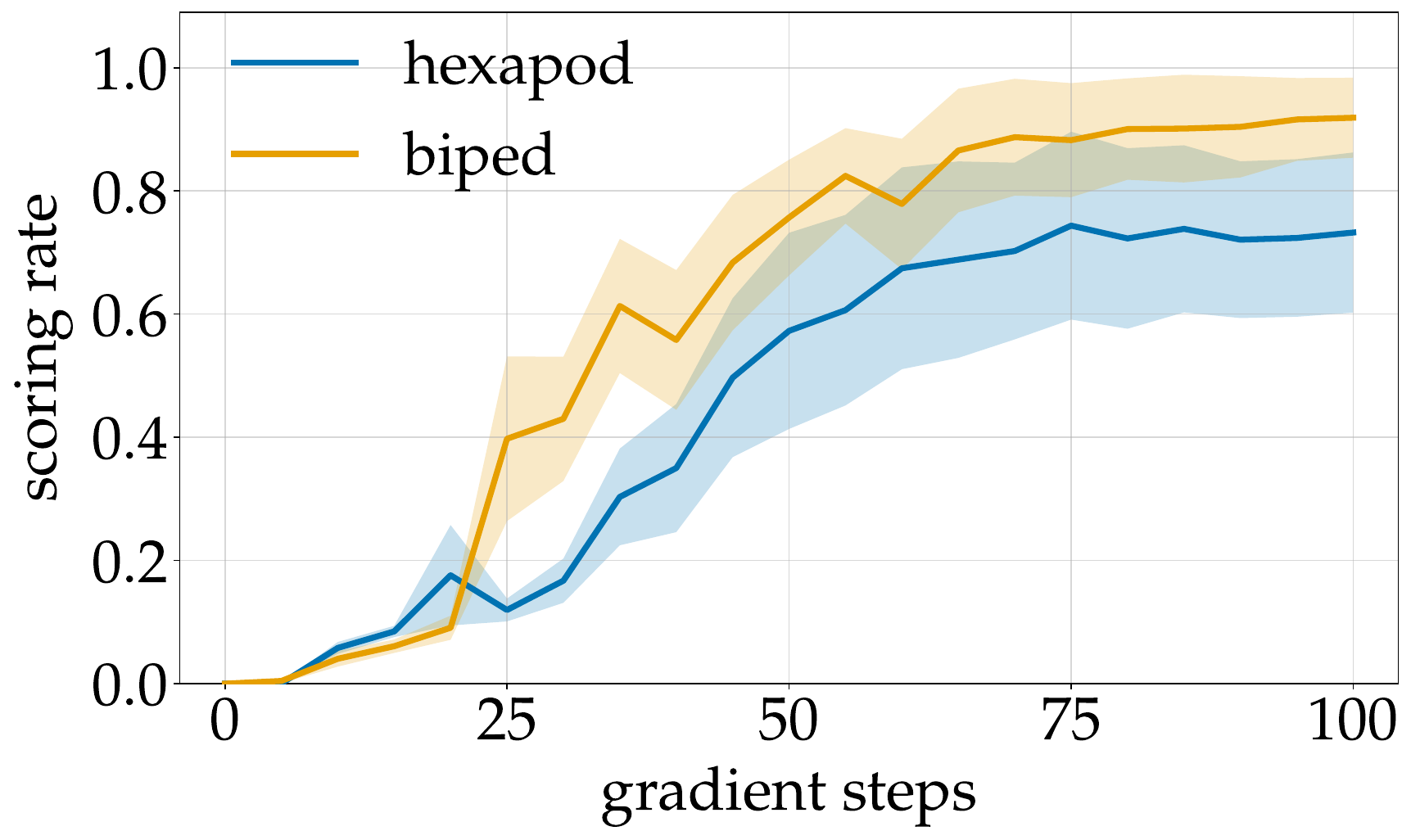}
    \caption{\textbf{Extension to other morphologies.} Scoring rate over gradient steps for a hexapod and a biped trained with Adam. Curves show mean $\pm$ standard error over 5 seeds; evaluation as described in Section~\ref{sec:results:single-agent-loco-manip}. Each morphology's evaluation set was drawn independently from $\Psi$ (Sect.~\ref{sec:methods:episode-distribution}), differing only in the minimum separation constraints, which vary with the size of the morphology.}
    \label{fig:appendix:other-morphologies}
\end{figure}
\vspace*{\fill}

\clearpage

\vspace*{\fill}
\begin{figure}[H]
    \centering
    \includegraphics[width=0.525\textwidth]{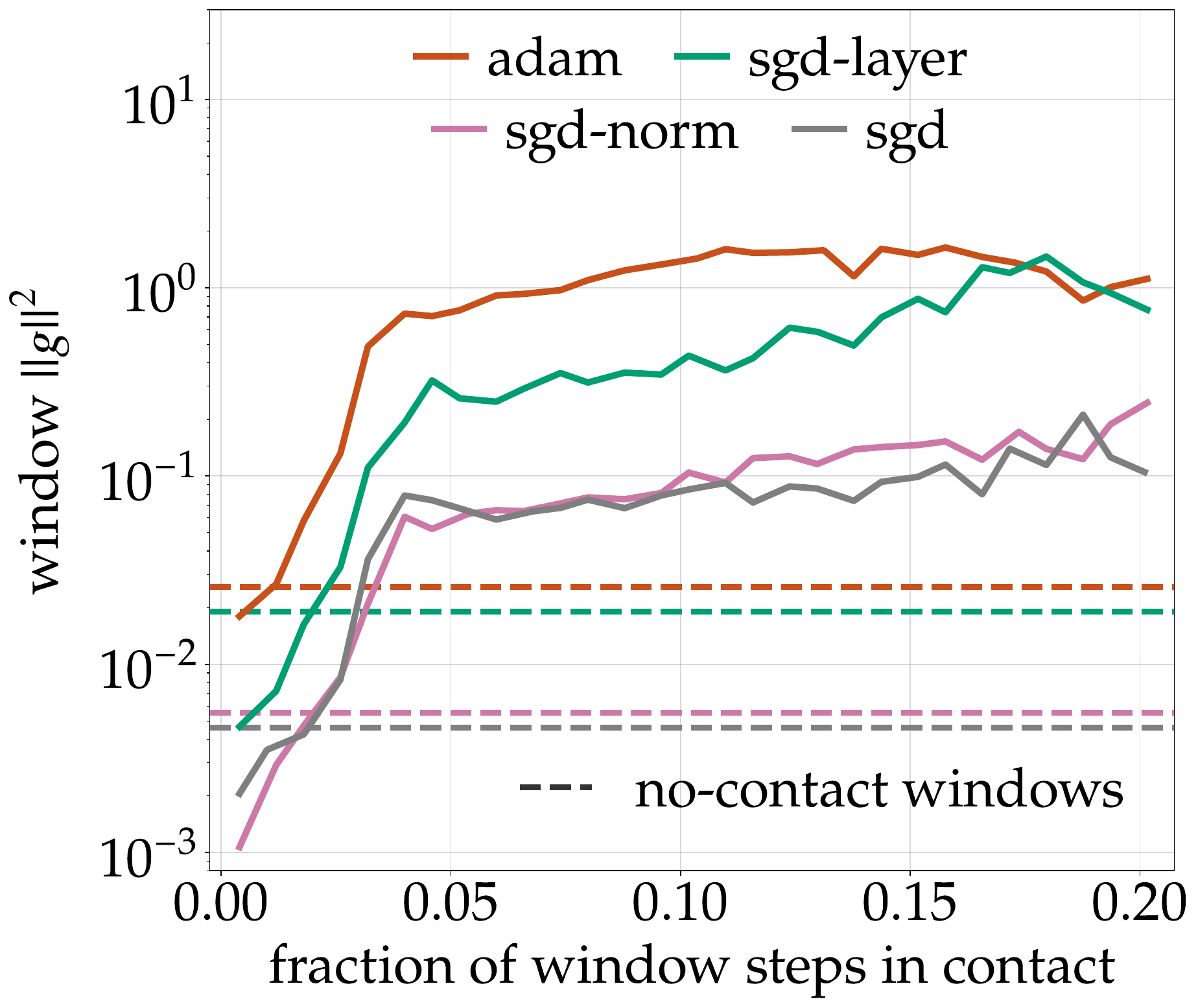}
    \caption{\textbf{Gradient energy rises with contact.} Per-window gradient energy $\|g\|^2$ versus the fraction of window steps with robot--ball contact, binned by that fraction (median per bin, 30 bins) and pooled over one run per optimizer. Dashed lines mark the median energy of no-contact windows. Windows in sustained contact ($> 5\%$ of steps) exhibited $\approx 10$--$80\times$ the energy of no-contact windows across all optimizers.}
    \label{fig:appendix:gradient-contact}
\end{figure}
\vspace*{\fill}
\begin{figure}[H]
    \centering
\includegraphics[width=0.525\textwidth]{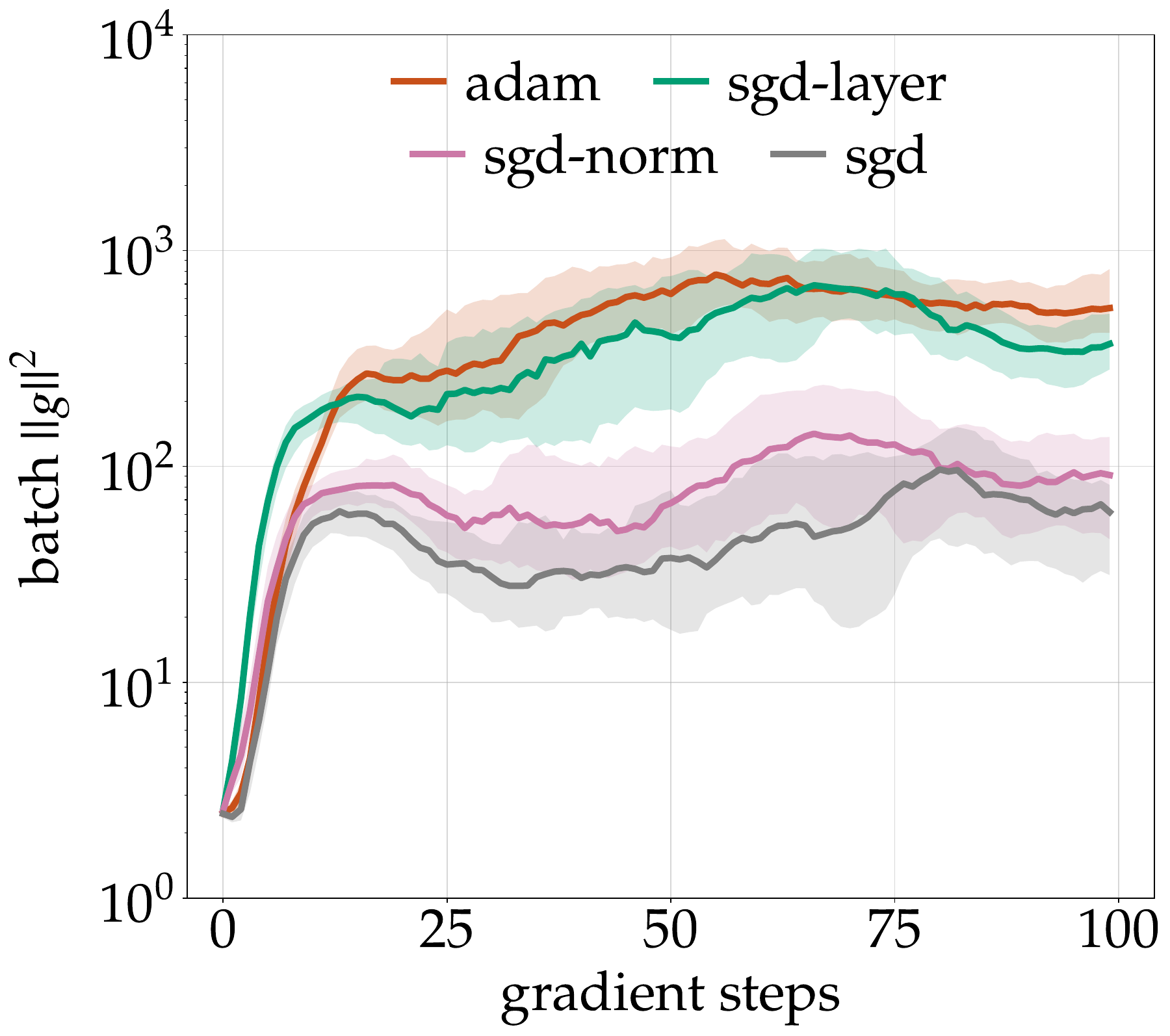}
    \caption{\textbf{Batch gradient energy rises early in training.} Energy $\|g\|^2$ of the batch-aggregate gradient at each step (median and interquartile band; 20 seeds) rose by 1.5--2.5 orders of magnitude as locomotion was learned and contact became frequent, then plateaued. Medians and bands smoothed with a 5-step centered moving average.}
    \label{fig:appendix:batch-gradient}
\end{figure}
\vspace*{\fill}

\clearpage

\vspace*{\fill}
\begin{figure}[H]
    \centering
\includegraphics[width=\textwidth]{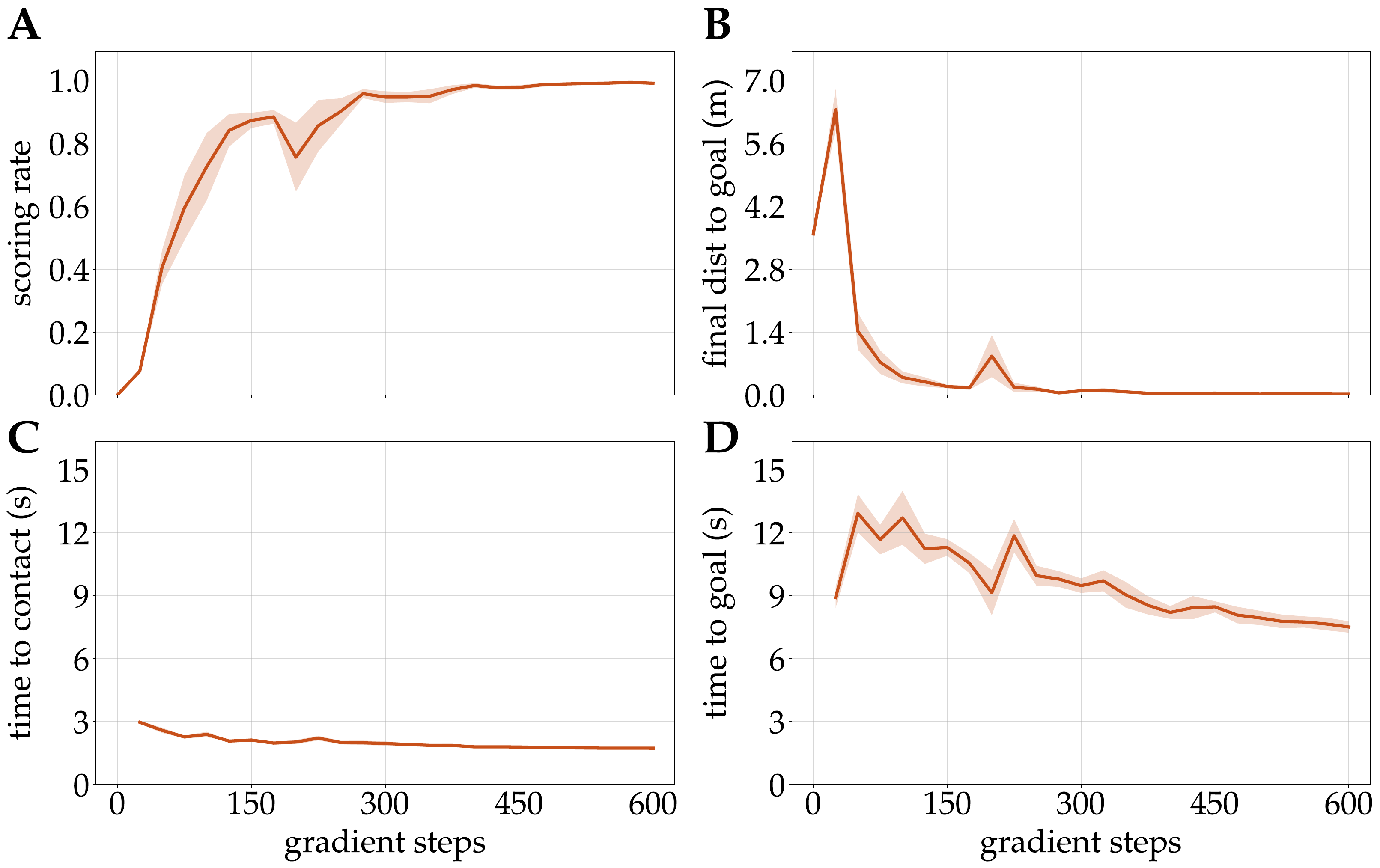}
    \caption{\textbf{Performance of a cooperative pair.} Two quadrupeds sharing one policy were trained with Adam for 600 steps. Panels \textbf{A}--\textbf{D} as in Figure~\ref{fig:results:performance}A--D; time to contact is the first touch by either robot. Mean $\pm$ standard error over 5 seeds, evaluated as in Section~\ref{sec:results:single-agent-loco-manip} on a separate 500-episode set drawn from $\Psi$ with two robots. The second robot helped rather than hindered: pairs scored in nearly every episode by step 300 (A, B), and time to contact (C) and to goal (D) were shorter than in the single-agent setting on the same field, though the pair was also afforded $6\times$ more training.}
    \label{fig:appendix:cooperative-performance}
\end{figure}
\vspace*{\fill}
\begin{figure}[H]
    \centering
\includegraphics[width=0.89\textwidth]{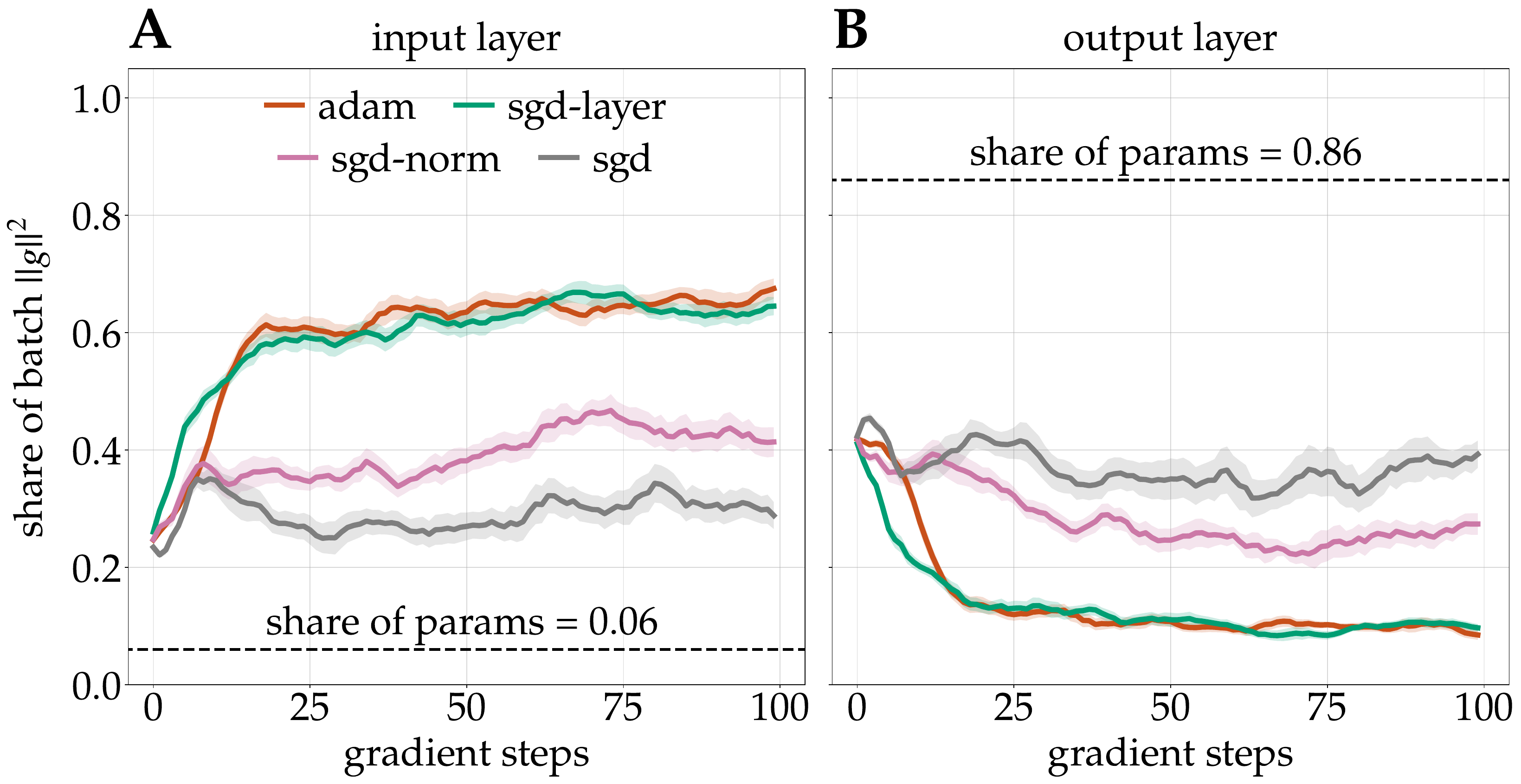}
    \caption{\textbf{Gradient energy is skewed across layers.} Fraction of batch gradient energy $\|g\|^2$ held by the controller's input (\textbf{A}) and output (\textbf{B}) layers over training (mean $\pm$ standard error over a 10-seed subset of the runs in Sect.~\ref{sec:results:single-agent-loco-manip}). Dashed lines mark each layer's share of total network parameters. From initialization, the output layer held an order of magnitude less energy per parameter than the input layer. SGD retained this allocation and SGD-norm shifted it modestly; under Adam and SGD-layer the skew grew much greater. Means and standard error bands smoothed with a 5-step centered moving average.}
    \label{fig:appendix:gradient-layer-share}
\end{figure}

\clearpage

\subsubsection{\edit{Ablations, Sweeps, and Baselines}}
\label{section:ablations}

\vspace{-15pt}

\edit{\paragraph{Matched simulation budget across batch sizes.}
\label{matched-sim-budget}
The batch sweep of Fig.~\ref{fig:results:batch-sweep} fixed the number of gradient steps and the learning rate, so smaller batches also reduced the total number of simulation steps and increased the learning rate per sample. We retrained $B \in \{32, 64, 128\}$ for 800, 400, and 200 updates, matching the baseline’s ($B = 256$) simulation budget, first at the original learning rate (Appx.~\ref{sec:appendix:optimizer-learning-rate-selection}) and then with the learning rate scaled down by batch size (Tab.~\ref{table:appendix:batch-budget}). Matching the simulation budget alone recovered $B = 128$, which exceeded the baseline’s scoring rate. At $B \le 64$, increasing the number of updates alone was insufficient, but scaling down the learning rate brought both ($B \in \{32, 64\}$) above the baseline (0.93 and 0.92 compared to 0.84), with no seed below 0.70, compared with a worst seed of 0.10 for the baseline. Smaller batches---paired with a greater number of small steps---thus produced more stable training and erased the batch size advantage reported in Figure~\ref{fig:results:batch-sweep}. However, consistent with Figure~\ref{fig:results:batch-sweep}, every configuration learned locomotion, with time to contact ranging from 2.9 to 4.4~s. After scaling learning rates, $B \in \{32, 64\}$ bettered the baseline's 3.42~s, while the unscaled-learning-rate configurations lagged by about 1~s. Because smaller batch sizes required more gradient steps they were 4--7$\times$ slower in wall clock over the same simulation budget.}

\begin{table}[h]
\centering
\vspace{10pt}
\small
\renewcommand{\arraystretch}{1.2}
\edit{
\begin{tabular}{|c|c|c|c|c|c|c|}
\hline
\textbf{$B$} & \textbf{LR} & \textbf{Updates} & \textbf{Scoring rate} & \textbf{Seed range} & \textbf{Time to contact} & \textbf{Wall clock} \\
\hline
256 & 0.007   & 100 & $0.84 \pm 0.05$ & 0.10--1.00 & $3.42 \pm 0.14$ s & 48 s  \\ \hline
128 & 0.007   & 200 & $0.97 \pm 0.01$ & 0.90--1.00 & $2.92 \pm 0.04$ s & 86 s  \\ \hline
64  & 0.007   & 400 & $0.67 \pm 0.08$ & 0.15--1.00 & $4.21 \pm 0.30$ s & 170 s \\ \hline
64  & 0.0035  & 400 & $0.93 \pm 0.03$ & 0.70--1.00 & $3.09 \pm 0.10$ s & 170 s \\ \hline
32  & 0.007   & 800 & $0.63 \pm 0.09$ & 0.09--0.94 & $4.43 \pm 0.35$ s & 320 s \\ \hline
32  & 0.0035  & 800 & $0.78 \pm 0.08$ & 0.17--1.00 & $3.68 \pm 0.28$ s & 320 s \\ \hline
32  & 0.00175 & 800 & $0.92 \pm 0.02$ & 0.74--1.00 & $3.20 \pm 0.16$ s & 320 s \\ \hline
\end{tabular}
\caption{\textbf{Batch size at matched simulation budget.} Final scoring rate (with range across seeds) and time to first contact (mean $\pm$ standard error over 10 seeds; 20 for $B = 256$) with the number of updates scaled to match the baseline's total simulation steps, at the baseline learning rate and with the learning rate scaled to batch size. Wall clock time estimated from per-update timings.}
\label{table:appendix:batch-budget}
}
\end{table}

\edit{\paragraph{Window length.}
\label{window-length-sweep}
We tested additional window lengths (Sect.~\ref{sec:methods:episode-distribution}), $H \in \{50, 125, 250\}$ alongside the baseline $H = 500$, training the quadruped with Adam and scaling the number of gradient steps by $500/H$ to match the baseline's total simulation steps (Tab.~\ref{table:appendix:window-sweep}). At $H \le 125$, policies collapsed to inaction and never contacted the ball. These windows were too short---less than one gait cycle of the controller---to reduce the approach loss through locomotion toward the ball, so the effort penalty dominated and actuation collapsed. At $H = 250$ ($\approx 1.8$ gait cycles), locomotion was learned comparably to the baseline but manipulation was poor (scoring rate 0.52 vs. 0.84). Total simulated steps were matched by construction, and shorter windows required less wall clock per update. However, the fixed overhead of each forward and backward pass accumulated over more updates, so total training time rose modestly as windows shortened (48 to 70~s).}

\begin{table}[h]
\centering
\vspace{10pt}
\small
\renewcommand{\arraystretch}{1.2}
\edit{
\begin{tabular}{|c|c|c|c|c|}
\hline
\textbf{$H$} & \textbf{Updates} & \textbf{Scoring rate} & \textbf{Time to contact} & \textbf{Wall clock} \\
\hline
500 & 100  & $0.84 \pm 0.05$ & $3.42 \pm 0.14$~s & 48 s \\ \hline
250 & 200  & $0.52 \pm 0.06$ & $2.97 \pm 0.13$~s & 49 s \\ \hline
125 & 400  & $0.00$          & None     & 58 s \\ \hline
50  & 1000 & $0.00$          & None     & 70 s \\ \hline
\end{tabular}
\caption{\textbf{Window length ablation.} Final scoring rate and time to contact (mean $\pm$ standard error over 10 seeds; 20 for $H = 500$) and training wall clock (estimated from per-step measurements) at matched total simulation steps. ``None'' indicates no contact.}
\label{table:appendix:window-sweep}
}
\end{table}

\clearpage
\edit{\paragraph{Learning rate schedule.}
\label{cosine-schedule-ablation}
To test the cosine schedule's role in ordering optimizer performance, we removed it along with the linear warmup phase and trained each optimizer at a constant learning rate equal to its swept initial value (Sect.~\ref{sec:appendix:optimizer-learning-rate-selection}), in the single-agent setting with the quadruped. The ordering of Figure~\ref{fig:results:performance} was preserved (Tab.~\ref{table:appendix:scheduler-ablation}). Adam was indifferent to the schedule, while every SGD variant declined and plain SGD collapsed. We did not isolate the cause, but the pattern is consistent with the gradient properties reported in Section~\ref{sec:results:gradient-analysis}. Plain SGD receives contact-induced gradient spikes (Figs.~\ref{fig:appendix:gradient-contact}, ~\ref{fig:appendix:batch-gradient}) at full magnitude. The fixed-norm variants are immune to gradient magnitude, but their step size is also unaffected by how reliable the aggregate direction is, which annealing may mitigate. Adam's per-coordinate normalization would address both.}

\begin{table}[h]
\centering
\vspace{10pt}
\small
\renewcommand{\arraystretch}{1.2}
\edit{
\begin{tabular}{|l|c|c|}
\hline
\textbf{Optimizer} & \textbf{Cosine (20 seeds)} & \textbf{Constant (10 seeds)} \\
\hline
Adam      & $0.84 \pm 0.05$ & $0.87 \pm 0.05$ \\ \hline
SGD       & $0.53 \pm 0.07$ & $0.08 \pm 0.03$ \\ \hline
SGD-norm  & $0.57 \pm 0.07$ & $0.41 \pm 0.09$ \\ \hline
SGD-layer & $0.81 \pm 0.04$ & $0.68 \pm 0.08$ \\ \hline
\end{tabular}
\caption{\textbf{Learning rate schedule ablation.} Final scoring rate (mean $\pm$ standard error) with the cosine schedule of Sect.~\ref{sec:methods:optimization} and with a constant learning rate at the same initial value (Tab.~\ref{table:appendix:lr-sweep}).}
\label{table:appendix:scheduler-ablation}
}
\end{table}

\edit{\paragraph{Training length.}
\label{training-length}
To test whether performance plateaus with additional updates, we trained the single-agent quadruped with Adam for 1,000 gradient updates at the baseline learning rate, with the cosine schedule stretched to the full run (9 seeds). Scoring rate reached $0.95 \pm 0.02$ near update 200 and then slowly declined, to $0.69 \pm 0.05$ at update 1,000. Single-agent performance therefore improves beyond the 100-update allocation (Sect.~\ref{sec:results:single-agent-loco-manip}), but longer runs likely require retuning the learning rate or its schedule.}

\edit{\paragraph{REINFORCE baseline.}
\label{reinforce-baseline}
To investigate whether a zeroth-order policy gradient method could train policies in our setting we replaced the analytic gradient with a REINFORCE estimate, leaving all other training settings unchanged. Experiments were conducted in the single-agent setting with the quadruped morphology. At every controller invocation we added independent Gaussian noise to the action head's pre-activation output $u$ to produce action $a$ such that $a = \tanh(u + \sigma\epsilon)$ with $\epsilon \sim \mathcal{N}(0, I)$. Evaluation used $\sigma = 0$. The gradient estimate was computed as $\hat{g} = \frac{1}{B}\sum_b \frac{L_b - \bar{L}}{\sigma}\sum_t \epsilon_{b,t}^{\top}\nabla_\theta u_{b,t}$ where $L_b$ is the loss of the $b$-th rollout, $\bar{L}$ is the batch average loss, and $\theta$ are the policy parameters (Sect.~\ref{sec:methods:neural-controller}) and $t$ ranges over controller invocations. We swept $\sigma \in \{0.03, 0.1, 0.3, 1.0\}$ and learning rate in $\{0.0007, 0.002, 0.007\}$ with three seeds each, at $B = 256$ and $100$ gradient updates, identical to the settings in Section~\ref{sec:results:single-agent-loco-manip}. At $\sigma = 1.0$ the exploration noise destabilized the simulation and no valid update was produced; in all other configurations no policy touched the ball in any evaluation episode. We then extended training at $\sigma = 0.3$ to $1{,}000$ updates (learning rates $0.0007$ and $0.002$, three seeds each), to $10{,}000$ updates (learning rate $0.0007$, one seed), and to $10{,}000$ updates at $B = 1{,}792$, the largest batch that fits on our GPU (one seed). In every case the scoring rate was $0.00$ with no ball contact at any checkpoint. The last configuration simulated nearly $9 \times 10^9$ transitions in contrast to the $12.8 \times 10^6$ used by training with analytic policy gradients, which trained to a mean scoring rate as high as 0.97 (Tab.~\ref{table:appendix:batch-budget}). Because every other component of training was unchanged, the analytic gradient itself, rather than the training procedure, is what made learning possible at this budget. Future studies may consider additional variance reduction techniques; however, the size of the action space in this setting makes the policy gradient estimator’s variance a formidable obstacle.}

\end{document}